\PassOptionsToPackage{table,dvipsnames}{xcolor}
\PassOptionsToPackage{hyphens}{url}
\documentclass[10pt,letterpaper]{streamapd}
\usepackage[T1]{fontenc}
\usepackage{mathpazo}
\usepackage{amsmath,amssymb}
\usepackage{adjustbox}
\usepackage{wrapfig}
\usepackage[numbers,sort&compress]{natbib}
\usepackage{multirow,makecell,pifont}
\usepackage{fontawesome5}
\usepackage[font=footnotesize,skip=3pt,subrefformat=parens]{subcaption}
\usepackage[shortlabels,inline]{enumitem}

\providecommand{\cmark}{\ding{51}}

\newcommand{\authorentry}[3]{\textcolor{youtuText}{#1}\textsuperscript{#2}}
\title{StreamAPD: Self-Improving Offline Video LLMs for Online Interaction via Agentic Policy Distillation}
\author{%
\authorentry{Hongbo Liu}{1}{Hongbo_Liu7}\quad
\authorentry{Peixian Chen}{2}{Peixian_Chen2}\quad
\authorentry{Kai Zou}{3}{Kai_Zou4}\quad
\authorentry{Dian Zheng}{4}{Dian_Zheng1}\\
\authorentry{Xiaozhe Li}{1}{Xiaozhe_Li2}\quad
\authorentry{Zican Hu}{5}{Zican_Hu1}\quad
\authorentry{Peiyuan Zhang}{6}{Peiyuan_Zhang3}\quad
\authorentry{Mengdan Zhang}{2}{Mengdan_Zhang2}\\
\authorentry{Sihan Liu}{2}{Sihan_liu6}\quad
\authorentry{Wei Liu}{2}{Wei_Liu46}\quad
\authorentry{Weibo Gu}{2}{Weibo_Gu2}\quad
\authorentry{Shengjie Zhao}{1,\faEnvelope[regular]}{Shengjie_Zhao1}}
\affiliation{%
\textsuperscript{1}Tongji University\qquad\textsuperscript{2}Tencent Youtu Lab\\
\textsuperscript{3}Tencent TEG\qquad
\textsuperscript{4}The Chinese University of Hong Kong\\
\textsuperscript{5}Nanjing University\qquad\textsuperscript{6}Shanghai Jiao Tong University}
\newcommand{\maketitlesupplementary}{%
  \renewcommand{\thepage}{S\arabic{page}}%
  }
\gdef\metadatalist{%
  \metadataformat[\raisebox{-0.1em}{\includegraphics[height=1em]{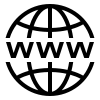}} Project]{\url{https://alexios-hub.github.io/StreamAPD-Page}}\par
  \metadataformat[\raisebox{-0.1em}{\includegraphics[height=1em]{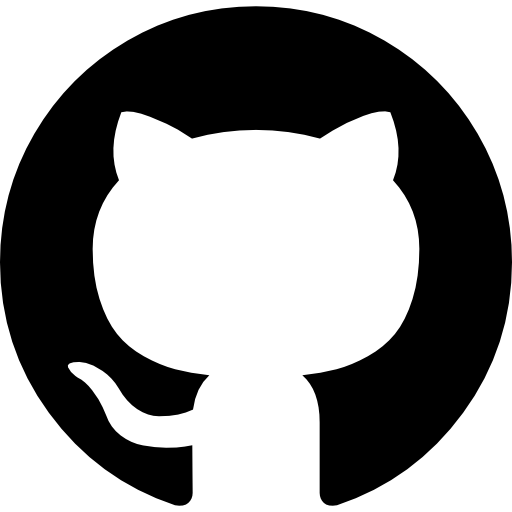}} Code]{\url{https://github.com/Alexios-hub/StreamAPD}}
}
\begin{document}
\begin{abstract}
Video understanding has become a standard capability for mainstream Multimodal Large Language Models (MLLMs), improving rapidly with their iterative advancements. 
However, their performance in streaming video interaction has noticeably stagnated. 
We attribute this discrepancy to two major gaps. 
First, the temporal scope required by a streaming query frequently misaligns with the global context assumed in offline settings; we define this as \textit{Intent Mismatch}. 
Second, offline-trained models inherently lack the ability to remain silent when appropriate; we define this as \textit{Proactive Mismatch}. 
To bridge both gaps, we first introduce \textbf{StreamAgent}, a training-free agentic framework that guides offline MLLMs to focus on current frames before retrieving earlier evidence on demand, and to actively control when to respond. 
While StreamAgent brings broad gains without training, its multi-step pipeline requires extra computation and remains susceptible to errors in intermediate frame selection and response filtering. 
To address this, we propose \textbf{StreamAPD}, a single-stage, self-supervised agentic policy distillation paradigm. 
By using StreamAgent built on the same base model as a teacher, StreamAPD internalizes this multi-step behavior directly into the model weights for end-to-end inference. 
Experiments across nine streaming benchmarks and three MLLM backbones show that StreamAPD matches or surpasses StreamAgent and existing online MLLMs while preserving the models' offline video understanding capabilities, achieving broad and substantial gains across streaming perception, memory, and proactive interaction (e.g., up to \textbf{+13.13} points in Overall score and \textbf{+28.40} points on StreamingBench Proactive).
\end{abstract}
\maketitle
\vspace{-20pt}
\begin{figure}[!htbp]
\centering
\includegraphics[width=\textwidth]{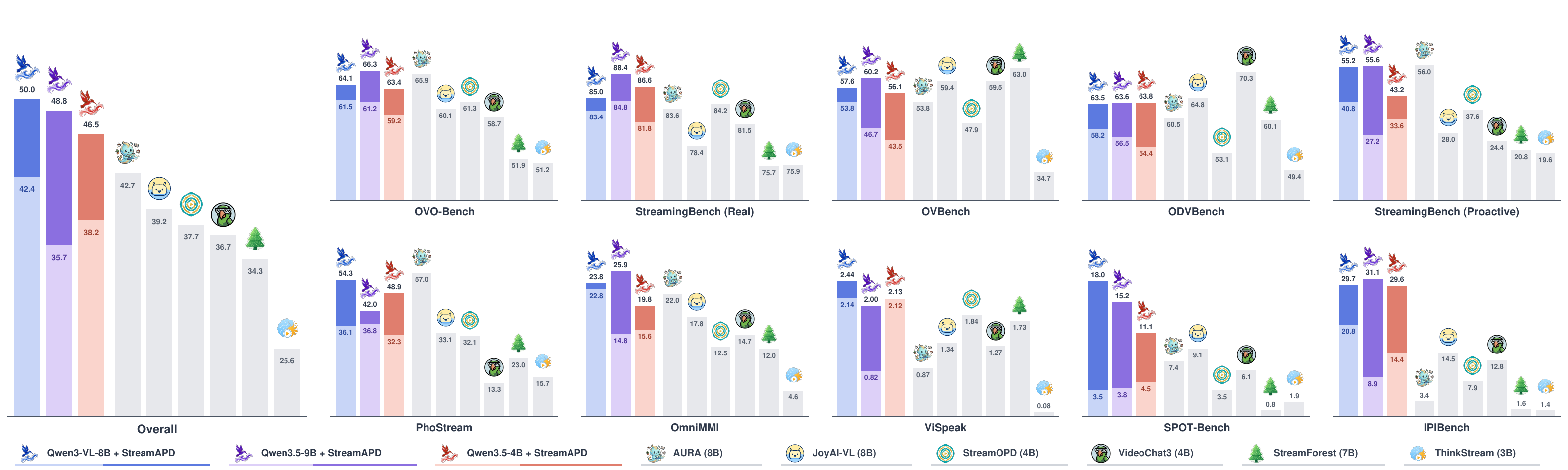}
\caption{Performance overview across nine streaming video benchmarks. For our three models (\textbf{Qwen3-VL-8B}, \textbf{Qwen3.5-9B}, and \textbf{Qwen3.5-4B}), the pale lower bar indicates the original offline backbone score and the darker upper bar denotes the gain achieved by \textbf{StreamAPD}.}
\label{fig:teaser}
\end{figure}
\section{Introduction}
\label{sec:intro}
\begin{wrapfigure}{r}{0.48\textwidth}\vspace{-7pt}
    \centering
    \includegraphics[width=\linewidth]{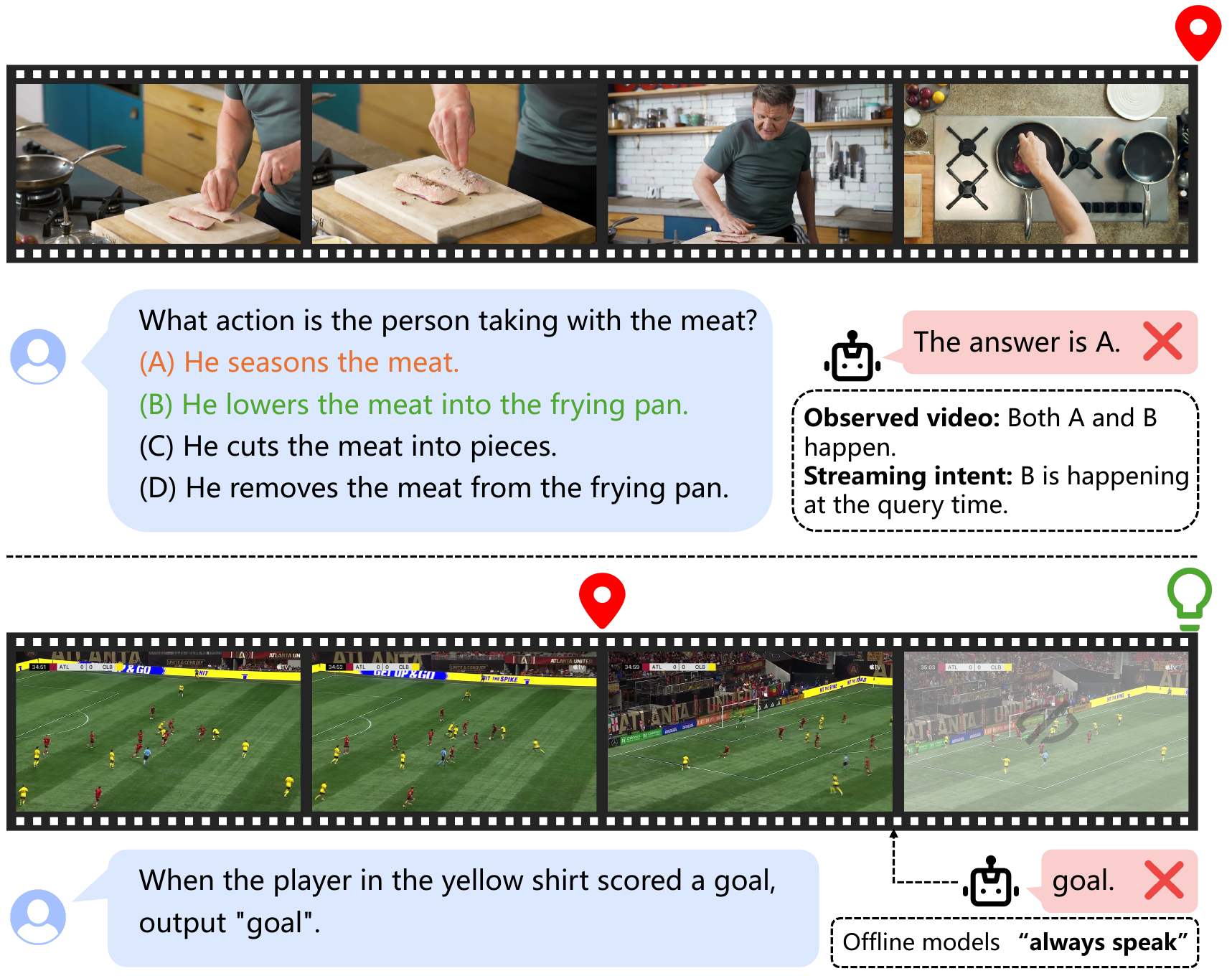}
    \caption{Two mismatches between offline video understanding and streaming interaction, illustrated with Qwen3-VL-8B-Instruct. \textbf{Top} (from StreamingBench~\cite{lin2024streamingbench}): The model selects an action supported by earlier observations but inconsistent with the state at the query time (\textit{Intent Mismatch}). \textbf{Bottom} (from Phostream~\cite{lu2026phostream}): The model responds before the requested event occurs (\textit{Proactive Mismatch}).}
    \label{fig:taskgap}
\end{wrapfigure}

Recent Multimodal Large Language Models (MLLMs)~\cite{qwen2026qwen35,bai2025qwen3vltechnicalreport,xu2025qwen3omnitechnicalreport,singh2026openaigpt5card,google2025gemini,gemmateam2026gemma4technicalreport,zhu2025internvl3,wang2025internvl35advancingopensourcemultimodal} have achieved remarkable progress in offline video understanding~\cite{videomme,videommmu,MMVU,wu2024longvideobenchbenchmarklongcontextinterleaved}. 
In practice, real-world applications such as live-stream assistants and embodied agents demand streaming video understanding~\cite{xia2026streamingvideoinstructiontuning,lin2024streamingbench,ovobench,zeng2026onestreamer}, where models must continuously process untrimmed video streams and interact with users in real time. 
However, a counter-intuitive gap persists: strong offline video capability does not naturally translate into effective streaming interaction, where even frontier MLLMs frequently struggle~\cite{chatterjee2026spot,li2026ipibench,wen2026evostreaming,lu2026phostream,wang2025omnimmi}.

Existing efforts to bridge this gap typically rely on specialized memory mechanisms~\cite{xie2026fluxmemadaptivehierarchicalmemory,yiheng2026rememstreamingvideounderstanding,zeng2025streamforestefficientonlinevideo,zeng2026onestreamer}, inference-time controllers~\cite{wang2026provmemproactivememorystreaming,li2026ipibench,guo2026pace}, or large-scale post-training~\cite{xia2026streamingvideoinstructiontuning,liu2026thinkingstreamingvideo,tian2026syncprosynchronousreasoningresponding}. 
Memory-based methods extend the accessible history through visual token compression~\cite{xie2026fluxmemadaptivehierarchicalmemory,yiheng2026rememstreamingvideounderstanding,zeng2025streamforestefficientonlinevideo} or text summaries~\cite{zeng2026onestreamer,liu2026thinkingstreamingvideo,zhang2026streamarenacontinuousinteractivelonghorizon}, but risk losing fine-grained visual details needed by future queries. 
Training-free controllers~\cite{wang2026provmemproactivememorystreaming,li2026ipibench,guo2026pace} improve response timing, yet rely on hand-crafted rules and complex inference pipelines. 
Prior post-training approaches~\cite{xia2026streamingvideoinstructiontuning,liu2026thinkingstreamingvideo,zeng2026onestreamer,tian2026syncprosynchronousreasoningresponding} directly enhance the model's streaming capability, but typically require costly data curation and supervision formats tied to specific memory and interaction protocols. 
This leads us to ask: \emph{What prevents strong offline MLLMs from succeeding in streaming interaction, and can we adapt them without architectural changes or specific annotation designs?}

We argue that the bottleneck lies not in basic visual perception, but mainly in two behavioral mismatches between offline training and streaming deployment.
The first is \textit{Intent Mismatch}: in streaming interaction, a user's query is naturally anchored to the present moment (typically asking about the current state, or occasionally recalling an earlier event), while offline MLLMs interpret the query as referring to the observed video as a whole. 
For example, Figure~\ref{fig:taskgap} (top) shows a question from StreamingBench~\cite{lin2024streamingbench} answered by Qwen3-VL-8B-Instruct~\cite{bai2025qwen3vltechnicalreport}. 
The model selects an earlier seasoning action while the person is now placing the meat into a pan; although supported by earlier observations, it misses the user's implicit intent at the query time.
The second is \textit{Proactive Mismatch}: offline models often exhibit an ``always speak'' bias~\cite{chatterjee2026spot,lu2026phostream}, while streaming requests may require silence and continued observation until a specified event occurs, as shown in Figure~\ref{fig:taskgap} (bottom).

To address both mismatches, we first introduce \textbf{StreamAgent}, a training-free agentic framework built on the base offline MLLM. For each incoming query, StreamAgent uses an \textit{Intent Router} to dispatch the request to either immediate answering or proactive monitoring. 
For immediate answering, it prioritizes the latest clip via an \textit{Evidence Sufficiency Check} and actively retrieves earlier clips when current observations are insufficient. 
For proactive monitoring, it continuously monitors the video stream and performs a \textit{Readiness Check} to decide whether to stay silent, retain current frames, or generate an answer, followed by a \textit{Response Review} module that suppresses duplicate responses for subsequent answers.
Without any parameter updates, StreamAgent substantially boosts streaming performance across diverse offline MLLMs, indicating that their limitation is mainly behavioral rather than perceptual.
Nevertheless, executing a multi-step agent at test time incurs extra computation and can suffer from sequential decision errors, such as discarding useful history during hard frame selection or over-filtering valid responses in multi-turn interactions.

To overcome these limitations, we propose \textbf{StreamAPD}, a single-stage, self-supervised agentic policy distillation paradigm. 
Using StreamAgent built on the same base model as a teacher, StreamAPD jointly trains the student model with a cross-entropy loss on response decisions (\texttt{</Response>} vs.\ \texttt{</Silence>}) and a distribution divergence loss that aligns the student's answer distribution on the full video stream with the teacher's distribution on selected evidence frames. 
At inference, the adapted model directly decides when to respond and generates answers in an end-to-end manner. 
By retaining the full visual window, StreamAPD avoids the multi-step errors of StreamAgent and preserves the base model's strengths.

Extensive experiments across nine streaming benchmarks and three MLLM backbones show that StreamAPD consistently matches or surpasses StreamAgent while preserving the base models' offline video understanding capabilities. 
Notably, StreamAPD achieves broad and substantial gains across both streaming perception/memory and proactive interaction (e.g., up to \textbf{+13.13} points in Overall score and \textbf{+28.40} points on StreamingBench Proactive), outperforming all compared offline and online baselines.

\section{Related Work}
\label{sec:related_work}

\subsection{Streaming Video Understanding}

Streaming video benchmarks evaluate continuous perception, historical recall, response timing, and multi-turn interaction~\cite{lin2024streamingbench,ovobench,lu2026phostream,shi2026riverrealtimeinteractionbenchmark,wang2025proactivevideoqa,chatterjee2026spot,azad2026streamreadylearninganswerlong,li2026ipibench}, as well as long-horizon memory and latency~\cite{jiang2026memento,xu2026streamingvlmrealtimeunderstandinginfinite,vasu2026vsasbenchrealtimeevaluationvisual,wen2026evostreaming}. To handle growing video histories, prior methods compress visual tokens into compact memories~\cite{zeng2025streamforestefficientonlinevideo,xie2026fluxmemadaptivehierarchicalmemory,zhang2026hermeskvcachehierarchical,chen2025streamkvstreamingvideoquestionanswering}, retrieve relevant segments on demand~\cite{chen2025streamkvstreamingvideoquestionanswering,yiheng2026rememstreamingvideounderstanding,jiang2026memento,xu2026sparesharedperceptionadaptive}, or summarize past frames into textual records~\cite{liu2026thinkingstreamingvideo,wang2026thinkwatchingonlinestreaming,zeng2026onestreamer,yao2026harnessingstreamingvideowild}. Recent studies~\cite{shen2026simplebaselinestreamingvideo,zhang2026weavetimestreamearlierframes,xu2026sparesharedperceptionadaptive} also show that the utility of historical context depends on the query and a clear separation between past and present frames, motivating selective inference methods~\cite{liang2026oasisondemandhierarchicalevent,chen2026flashbackknowingrememberstreaming} that expand history only when needed, as well as training-free controllers~\cite{ma2026responseg1explicitscenegraph,li2026ipibench,wang2026provmemproactivememorystreaming,guo2026pace} and modular agent systems~\cite{chatterjee2026spot,neupane2026foresightplanningfutureperception,yao2026harnessingstreamingvideowild,zhang2026streamarenacontinuousinteractivelonghorizon} that coordinate perception, memory retrieval, and response timing. Beyond inference-time designs, streaming instruction tuning~\cite{xia2026streamingvideoinstructiontuning,wang2026thinkwatchingonlinestreaming,zeng2026onestreamer,yang2025livestarlivestreamingassistant,li2026videochat3fullyopenvideo} and reinforcement learning~\cite{wang2025mmduet2,liu2026thinkingstreamingvideo,tian2026syncprosynchronousreasoningresponding} train models for continuous perception and response timing, alongside adaptations via temporal objectives~\cite{zhang2026weavetimestreamearlierframes}, readiness estimation~\cite{azad2026streamreadylearninganswerlong}, and self-generated trajectories~\cite{wen2026evostreaming}.

\subsection{On-Policy Distillation}

On-policy distillation (OPD)~\cite{gu2026minillmonpolicydistillationlarge,agarwal2024onpolicydistillationlanguagemodels} supervises student rollouts with dense teacher signals to reduce train--test mismatch. In self-distillation, the teacher shares the student's backbone but receives privileged context such as reasoning traces~\cite{zhao2026selfdistilledreasoneronpolicyselfdistillation}, environmental feedback~\cite{hübotter2026reinforcementlearningselfdistillation}, or agent experiences~\cite{wang2026skillsdskillconditionedselfdistillationmultiturn,zhang2026latentonpolicyselfdistillation}, with recent extensions incorporating peer rollouts~\cite{yu2026multirolloutonpolicydistillationpeer}, uncertainty~\cite{ke2026respectingselfuncertaintyonpolicyselfdistillation}, and outcome calibration~\cite{hou2026uniopdunifyingonpolicydistillation}. In multimodal OPD, privileged teacher context often comes from localized visual evidence such as image crops~\cite{yuan2026visionopdlearningfinedetails} or target video segments~\cite{wang2026videoopsdexploitingprivilegedvisual,wang2026lookmattersonpolicyselfdistillation}, alongside extensions to temporal grounding and multimodal reasoning~\cite{li2026videoopdefficientposttrainingmultimodal,hou2026uniopdunifyingonpolicydistillation}. For streaming video, StreamOPD~\cite{wu2026streamopd} distills thinking-mode reasoning over short windows, while Live-OPSD~\cite{du2026liveopsdonpolicyselfdistillationproactive} uses textual hints as privileged context during training to guide proactive responses.
\section{Method}
\label{sec:method}
\begin{figure*}[t]
    \centering
    \includegraphics[width=\textwidth]{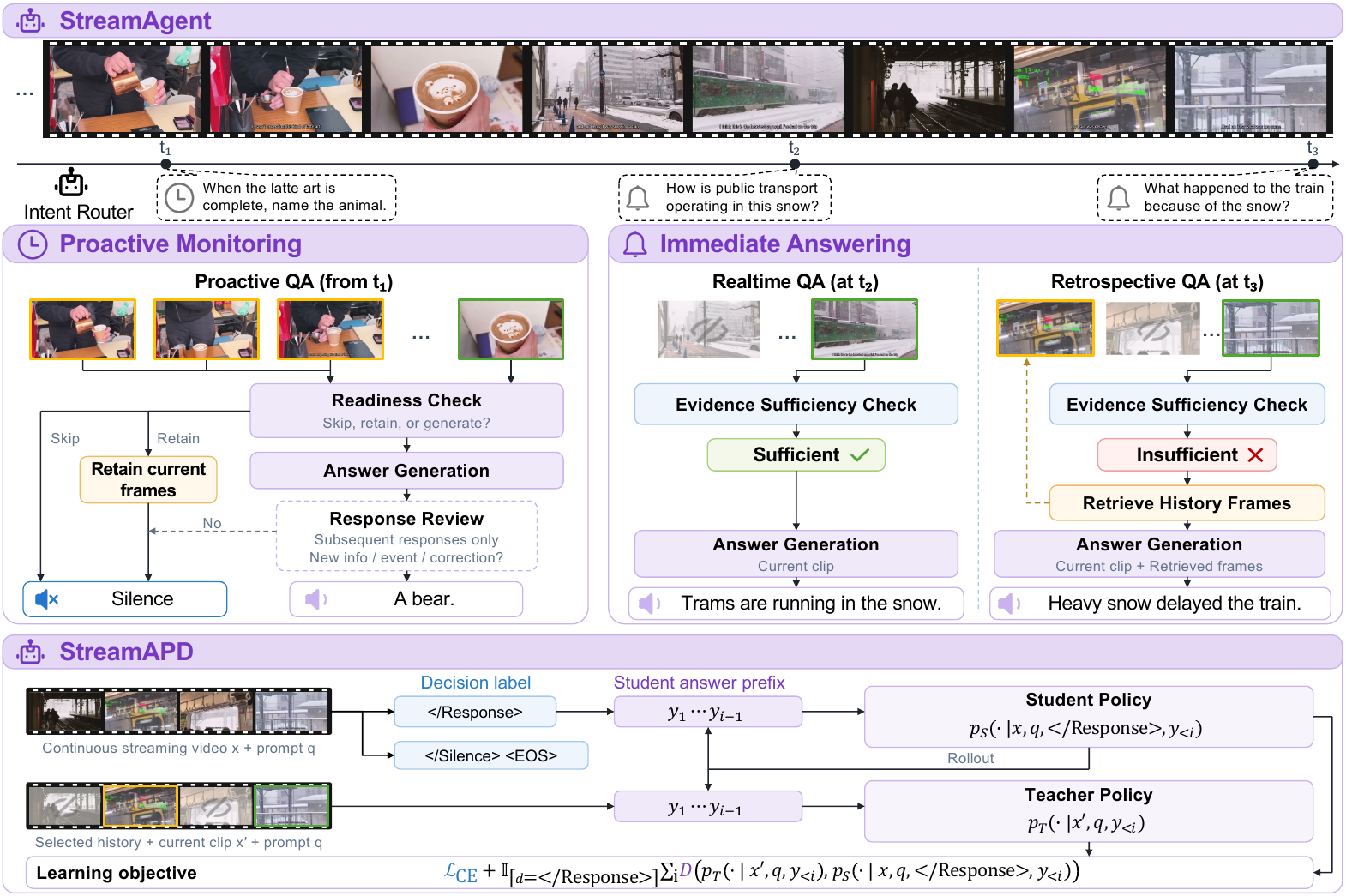}
    \caption{Overview of \textbf{StreamAgent} and \textbf{StreamAPD}. \textbf{Top:} StreamAgent uses an Intent Router to send each query to either Proactive Monitoring (deciding at each step whether to stay silent, retain frames, or respond) or Immediate Answering (using the current clip first and retrieving history frames only when needed). \textbf{Bottom:} StreamAPD distills StreamAgent into the base model through joint training with a cross-entropy loss ($\mathcal{L}_{\text{CE}}$) on the decision token and a response distillation loss ($\mathcal{L}_{\text{distill}}$) on the answer tokens.}
    \label{fig:method}
\end{figure*}
As shown in Figure~\ref{fig:method}, at any timestamp in streaming video interaction, a model observes the available video frames $x$ up to the current moment, together with the user prompt $q$. 
To address the \textit{Intent Mismatch} and \textit{Proactive Mismatch} of offline MLLMs on $(x, q)$, we first design the training-free \textbf{StreamAgent} framework (Section~\ref{subsec:streamagent}), and then internalize its multi-step behavior into the base model via \textbf{StreamAPD} (Section~\ref{subsec:streamapd}).

\subsection{StreamAgent}
\label{subsec:streamagent}

Offline MLLMs struggle in streaming scenarios because they entangle temporal evidence selection, response timing, and answer generation within a single inference over the full video buffer. 
StreamAgent decouples these decisions around the user's intent without updating model weights. 
When a query $q$ arrives, an Intent Router first dispatches it to either Immediate Answering (for questions about present or past events) or Proactive Monitoring (for requests that wait for a target condition or require ongoing updates).

In Immediate Answering (Figure~\ref{fig:method}, top right), StreamAgent follows a current-first, retrieve-on-demand principle. 
An Evidence Sufficiency Check first judges whether the latest clip alone is sufficient to answer $q$. 
If sufficient (e.g., at $t_2$), the model answers directly from the current clip, isolating present-state perception from historical distraction. 
Only when the current clip is insufficient (e.g., at $t_3$) does StreamAgent retrieve history frames: it evaluates earlier short clips in parallel to select relevant segments and combines them with the current clip as the focused context $x'$ for answer generation.

In Proactive Monitoring (Figure~\ref{fig:method}, top left), StreamAgent shifts the model from answering every prompt immediately to continuously observing the stream and responding only when appropriate.
As new frames arrive, a Readiness Check inspects the current clip, retained evidence frames, and dialogue history to decide whether to skip the current clip in silence, retain it in the evidence buffer while staying silent, or generate an answer once the requested condition is met. 
For subsequent responses after the initial answer, a Response Review compares each candidate answer against the latest sent response and suppresses it to silence unless it reports a new event occurrence, updated information, or a correction.
The prompts of StreamAgent are provided in the Appendix.

\subsection{StreamAPD}
\label{subsec:streamapd}

StreamAgent unlocks strong streaming capabilities in offline MLLMs without updating any parameters. 
However, running this multi-step pipeline at test time requires extra computation, and mistakes in intermediate frame selection or response filtering can hurt the final answer.
To overcome these limitations, we propose \textbf{StreamAPD}, an agentic policy distillation framework that transfers StreamAgent's response decisions and evidence-conditioned predictions into the base model (Figure~\ref{fig:method}, bottom).

Specifically, we initialize both the student policy $p_S$ and the teacher policy $p_T$ from the same base MLLM, and extend the student vocabulary with two special decision tokens, $s_{\text{res}}$ (\texttt{</Response>}) and $s_{\text{sil}}$ (\texttt{</Silence>}). 
At each timestamp, the student observes the continuous video stream $x$ with prompt $q$, while StreamAgent provides the target decision $d \in \{s_{\text{res}}, s_{\text{sil}}\}$ and, when responding, the selected visual evidence $x'$.

To prevent abundant silent steps in continuous streams from dominating training, we adopt Proactive State Transition Learning (PSTL)~\cite{zeng2026onestreamer} to subsample silent steps around state transitions, and supervise the decision prediction with a cross-entropy loss:
\begin{equation}
\mathcal{L}_{\text{CE}} = -\log p_S(d \mid x, q).
\label{eq:ce}
\end{equation}

When $d = s_{\text{res}}$, the student $p_S$ observes the full video stream $x$ and samples its own response sequence $y = (y_1, \dots, y_L)$ following $s_{\text{res}}$, while the teacher $p_T$ scores the same generated prefix $y_{<i}$ conditioned on the selected evidence $x'$. 
We align the student with the teacher across response tokens by minimizing a token-level divergence:
\begin{equation}
\mathcal{L}_{\text{distill}} = \sum_{i=1}^{L} D\bigl(p_T(\cdot \mid x', q, y_{<i}), p_S(\cdot \mid x, q, s_{\text{res}}, y_{<i})\bigr).
\label{eq:kl}
\end{equation}

Combining decision supervision and response distillation yields our overall training objective:
\begin{equation}
\mathcal{L} = \mathcal{L}_{\text{CE}} + \mathbb{I}_{[d = s_{\text{res}}]} \, \mathcal{L}_{\text{distill}}.
\label{eq:total}
\end{equation}

Through this single-stage joint optimization, StreamAPD achieves a natural offline to online adaptation without modifying the model architecture, designing extra memory modules, or relying on answer annotations from stronger external models. 
With only two added decision tokens, the model jointly learns when to respond and where to focus in time without pruning its visual input. 
In inference, the model directly outputs $s_{\text{sil}}$ or $s_{\text{res}}$ followed by the answer end-to-end.

\section{Experiments}
\label{sec:exp}

\vspace{-4pt}
\subsection{Setup}

\paragraph{Training Details.}
We sample approximately 10K video--question pairs at 1 FPS from ThinkStream~\cite{liu2026thinkingstreamingvideo}, spanning retrospective understanding, real-time question answering, and proactive interaction, with StreamAgent decisions and selected evidence frames pre-extracted for efficiency. 
We implement StreamAPD upon verl~\cite{sheng2024hybridflow}, initializing both student and teacher from the same MLLM backbone unless otherwise specified, and adopt PSTL~\cite{zeng2026onestreamer} for balanced decision supervision and Jensen--Shannon divergence (JSD) for response distillation by default. 
During training, we freeze the visual encoder and multimodal projector, and optimize only the language model and newly added decision tokens for one epoch with a global batch size of 60 and a cosine learning rate schedule decaying from $10^{-6}$ to $10^{-7}$.

\paragraph{Models and Baselines.}
We apply StreamAgent and StreamAPD to three representative offline MLLM backbones, including Qwen3-VL-8B~\cite{bai2025qwen3vltechnicalreport}, Qwen3.5-9B, and Qwen3.5-4B~\cite{qwen2026qwen35}, and additionally study cross-size teacher scaling by distilling the 9B StreamAgent teacher into Qwen3.5-4B. 
We compare our models against both general 3B--9B offline video MLLMs and recent 3B--8B online streaming video MLLMs, as summarized in Table~\ref{tab:main_results}.

\paragraph{Benchmarks.}
We conduct a comprehensive evaluation across ten metrics from nine streaming video benchmarks in two categories. 
\textit{Perception \& Memory} assesses real-time visual perception and historical event recall across OVO-Bench (OVO)~\cite{ovobench}, StreamingBench Real-Time (SB-Real)~\cite{lin2024streamingbench}, OVBench~\cite{huang2025ovbench}, and ODVBench~\cite{zeng2025streamforestefficientonlinevideo}. 
\textit{Proactive Response} evaluates autonomous response timing and content quality across single and multi-turn streams on StreamingBench Proactive (SB-Pro)~\cite{lin2024streamingbench}, PhoStream~\cite{lu2026phostream}, OmniMMI~\cite{wang2025omnimmi}, ViSpeak~\cite{fu2025vispeak}, SPOT-Bench (SPOT)~\cite{chatterjee2026spot}, and IPIBench~\cite{li2026ipibench}.

\paragraph{Evaluation Settings and Metrics.}
Unless otherwise specified, we evaluate all offline baselines, StreamAgent, and StreamAPD under the same causal frame sampling setup with a sliding window of up to 64 recent frames at 1 FPS, while online streaming MLLMs use their official streaming interfaces and native memory mechanisms. 
Following each benchmark's official protocol, we report Timeliness-F1@5 for SPOT, LLM-judged scores for PhoStream and ViSpeak, and accuracy for all remaining benchmarks, using Qwen3.8-27B~\cite{qwen38} as a unified judge for open-ended responses to ensure consistent and reproducible evaluation. 
We also report the Overall mean across all ten metrics (with ViSpeak linearly rescaled from 0--5 to 0--100), and provide per-benchmark protocols and subtask results in the Appendix.

\subsection{Main Results}
\label{subsec:main_results}
\begin{table*}[htbp]
\centering
\caption{Main results across nine streaming video benchmarks. The best and second-best results in each column are \textbf{bolded} and \underline{underlined}. 
}
\label{tab:main_results}
\begingroup
\setlength{\tabcolsep}{2.6pt}
\renewcommand{\arraystretch}{1.16}
\definecolor{gain}{HTML}{0B8059}
\definecolor{loss}{HTML}{AA4D43}
\definecolor{apdrow}{HTML}{E8F5EF}
\definecolor{modeldivider}{HTML}{B7C9C0}
\small
\newlength{\scorewidth}
\newlength{\gainwidth}
\settowidth{\scorewidth}{\textbf{00.00}}
\settowidth{\gainwidth}{{\scriptsize(+00.00)}}
\newcommand{\tabhead}[1]{\makebox[\scorewidth][c]{#1}\hspace{0.18em}\makebox[\gainwidth][l]{}}
\newcommand{\tabscore}[1]{\makebox[\scorewidth][r]{#1}\hspace{0.18em}\makebox[\gainwidth][l]{}}
\newcommand{\result}[3]{\makebox[\scorewidth][r]{#1}\hspace{0.18em}\makebox[\gainwidth][l]{{\scriptsize\textcolor{#3}{(#2)}}}}
\resizebox{\textwidth}{!}{%
\begin{tabular}{@{}l*{11}{c}@{}}
\toprule
& \multicolumn{4}{c}{\textbf{Perception \& Memory}}
  & \multicolumn{6}{c}{\textbf{Proactive Response}} & \\
\cmidrule(lr){2-5}\cmidrule(lr){6-11}
Method & \tabhead{OVO} & \tabhead{SB-Real} & \tabhead{OVBench} & \tabhead{ODVBench}
& \hspace{0.6em}\tabhead{SB-Pro} & \tabhead{PhoStream} & \tabhead{OmniMMI}
& \tabhead{ViSpeak} & \tabhead{SPOT} & \tabhead{IPIBench} & \hspace{0.6em}\tabhead{Overall} \\
\midrule
\multicolumn{12}{c}{\textit{Streaming Video LLMs}} \\
\midrule
ThinkStream-3B~\cite{liu2026thinkingstreamingvideo} & \tabscore{51.15} & \tabscore{75.88} & \tabscore{34.74} & \tabscore{49.43} & \hspace{0.6em}\tabscore{19.60} & \tabscore{15.67} & \tabscore{4.63} & \tabscore{0.08} & \tabscore{1.93} & \tabscore{1.39} & \hspace{0.6em}\tabscore{25.60} \\
AURA-8B~\cite{lu2026auraalwaysonunderstandingrealtime} & \tabscore{\underline{65.85}} & \tabscore{83.60} & \tabscore{53.84} & \tabscore{60.52} & \hspace{0.6em}\tabscore{56.00} & \tabscore{\textbf{57.04}} & \tabscore{21.97} & \tabscore{0.87} & \tabscore{7.36} & \tabscore{3.39} & \hspace{0.6em}\tabscore{42.70} \\
VideoChat3-4B~\cite{li2026videochat3fullyopenvideo} & \tabscore{58.67} & \tabscore{81.48} & \tabscore{59.45} & \tabscore{\textbf{70.34}} & \hspace{0.6em}\tabscore{24.40} & \tabscore{13.30} & \tabscore{14.67} & \tabscore{1.27} & \tabscore{6.13} & \tabscore{12.78} & \hspace{0.6em}\tabscore{36.67} \\
JoyAI-8B~\cite{yao2026joyaivlinteractionrealtimevisionlanguageinteraction} & \tabscore{60.08} & \tabscore{78.44} & \tabscore{59.42} & \tabscore{\underline{64.76}} & \hspace{0.6em}\tabscore{28.00} & \tabscore{33.12} & \tabscore{17.77} & \tabscore{1.34} & \tabscore{9.05} & \tabscore{14.51} & \hspace{0.6em}\tabscore{39.20} \\
StreamOPD-4B~\cite{wu2026streamopd} & \tabscore{61.25} & \tabscore{84.24} & \tabscore{47.85} & \tabscore{53.12} & \hspace{0.6em}\tabscore{37.60} & \tabscore{32.08} & \tabscore{12.53} & \tabscore{1.84} & \tabscore{3.47} & \tabscore{7.94} & \hspace{0.6em}\tabscore{37.69} \\
StreamForest-7B~\cite{zeng2025streamforestefficientonlinevideo} & \tabscore{51.89} & \tabscore{75.72} & \tabscore{\textbf{62.96}} & \tabscore{60.05} & \hspace{0.6em}\tabscore{20.80} & \tabscore{23.04} & \tabscore{12.03} & \tabscore{1.73} & \tabscore{0.82} & \tabscore{1.60} & \hspace{0.6em}\tabscore{34.34} \\
\midrule
\multicolumn{12}{c}{\textit{Offline Video LLMs}} \\
\midrule
Qwen2.5-VL-3B~\cite{bai2025qwen25vltechnicalreport} & \tabscore{54.84} & \tabscore{79.12} & \tabscore{44.84} & \tabscore{50.68} & \hspace{0.6em}\tabscore{20.80} & \tabscore{27.62} & \tabscore{10.67} & \tabscore{2.16} & \tabscore{2.64} & \tabscore{1.14} & \hspace{0.6em}\tabscore{33.56} \\
Qwen2.5-VL-7B~\cite{bai2025qwen25vltechnicalreport} & \tabscore{57.15} & \tabscore{83.60} & \tabscore{46.25} & \tabscore{56.62} & \hspace{0.6em}\tabscore{36.40} & \tabscore{29.49} & \tabscore{12.40} & \tabscore{2.43} & \tabscore{3.96} & \tabscore{10.50} & \hspace{0.6em}\tabscore{38.49} \\
Qwen3-VL-4B~\cite{bai2025qwen3vltechnicalreport} & \tabscore{61.38} & \tabscore{83.32} & \tabscore{49.84} & \tabscore{58.21} & \hspace{0.6em}\tabscore{41.20} & \tabscore{38.92} & \tabscore{21.57} & \tabscore{\textbf{2.72}} & \tabscore{5.93} & \tabscore{24.53} & \hspace{0.6em}\tabscore{43.92} \\
InternVL3.5-8B~\cite{wang2025internvl35advancingopensourcemultimodal} & \tabscore{56.06} & \tabscore{79.68} & \tabscore{46.71} & \tabscore{51.59} & \hspace{0.6em}\tabscore{34.40} & \tabscore{19.73} & \tabscore{16.50} & \tabscore{2.56} & \tabscore{5.51} & \tabscore{0.70} & \hspace{0.6em}\tabscore{36.20} \\
MiniCPM-V-4.5-8B~\cite{yao2024minicpmvgpt4vlevelmllm} & \tabscore{59.63} & \tabscore{80.80} & \tabscore{47.63} & \tabscore{53.40} & \hspace{0.6em}\tabscore{32.00} & \tabscore{28.81} & \tabscore{13.10} & \tabscore{2.48} & \tabscore{6.41} & \tabscore{5.94} & \hspace{0.6em}\tabscore{37.74} \\
\midrule
\multicolumn{12}{c}{\textit{StreamAgent and StreamAPD (Ours)}} \\
\midrule
Qwen3-VL-8B~\cite{bai2025qwen3vltechnicalreport} & \tabscore{61.53} & \tabscore{83.36} & \tabscore{53.83} & \tabscore{58.22} & \hspace{0.6em}\tabscore{40.80} & \tabscore{36.07} & \tabscore{22.77} & \tabscore{2.14} & \tabscore{3.48} & \tabscore{20.77} & \hspace{0.6em}\tabscore{42.36} \\
\quad + StreamAgent & \result{63.34}{+1.82}{gain} & \result{85.20}{+1.84}{gain} & \result{55.91}{+2.08}{gain} & \result{63.91}{+5.69}{gain} & \hspace{0.6em}\result{\underline{58.00}}{+17.20}{gain} & \result{51.51}{+15.45}{gain} & \result{23.57}{+0.80}{gain} & \result{\underline{2.62}}{+0.49}{gain} & \result{16.46}{+12.98}{gain} & \result{21.46}{+0.68}{gain} & \hspace{0.6em}\result{\underline{49.18}}{+6.83}{gain} \\
\rowcolor{apdrow}
\quad + StreamAPD & \result{64.07}{+2.54}{gain} & \result{85.04}{+1.68}{gain} & \result{57.57}{+3.74}{gain} & \result{63.45}{+5.23}{gain} & \hspace{0.6em}\result{55.20}{+14.40}{gain} & \result{\underline{54.27}}{+18.21}{gain} & \result{23.80}{+1.03}{gain} & \result{2.44}{+0.30}{gain} & \result{\underline{18.00}}{+14.52}{gain} & \result{29.65}{+8.87}{gain} & \hspace{0.6em}\result{\textbf{49.99}}{+7.63}{gain} \\
\arrayrulecolor{modeldivider}\specialrule{0.35pt}{4pt}{4pt}\arrayrulecolor{black}
Qwen3.5-9B~\cite{qwen2026qwen35} & \tabscore{61.24} & \tabscore{84.76} & \tabscore{46.70} & \tabscore{56.52} & \hspace{0.6em}\tabscore{27.20} & \tabscore{36.77} & \tabscore{14.80} & \tabscore{0.82} & \tabscore{3.76} & \tabscore{8.89} & \hspace{0.6em}\tabscore{35.70} \\
\quad + StreamAgent & \result{64.13}{+2.90}{gain} & \result{86.60}{+1.84}{gain} & \result{56.58}{+9.88}{gain} & \result{62.79}{+6.27}{gain} & \hspace{0.6em}\result{52.40}{+25.20}{gain} & \result{47.58}{+10.81}{gain} & \result{\textbf{27.80}}{+13.00}{gain} & \result{2.31}{+1.49}{gain} & \result{\textbf{18.96}}{+15.21}{gain} & \result{17.81}{+8.92}{gain} & \hspace{0.6em}\result{48.08}{+12.38}{gain} \\
\rowcolor{apdrow}
\quad + StreamAPD & \result{\textbf{66.33}}{+5.10}{gain} & \result{\textbf{88.36}}{+3.60}{gain} & \result{\underline{60.17}}{+13.47}{gain} & \result{63.63}{+7.10}{gain} & \hspace{0.6em}\result{55.60}{+28.40}{gain} & \result{42.00}{+5.23}{gain} & \result{\underline{25.93}}{+11.13}{gain} & \result{2.00}{+1.18}{gain} & \result{15.24}{+11.49}{gain} & \result{\textbf{31.09}}{+22.20}{gain} & \hspace{0.6em}\result{48.84}{+13.13}{gain} \\
\arrayrulecolor{modeldivider}\specialrule{0.35pt}{4pt}{4pt}\arrayrulecolor{black}
Qwen3.5-4B~\cite{qwen2026qwen35} & \tabscore{59.17} & \tabscore{81.80} & \tabscore{43.46} & \tabscore{54.35} & \hspace{0.6em}\tabscore{33.60} & \tabscore{32.28} & \tabscore{15.57} & \tabscore{2.12} & \tabscore{4.53} & \tabscore{14.39} & \hspace{0.6em}\tabscore{38.15} \\
\quad + StreamAgent & \result{60.54}{+1.37}{gain} & \result{83.36}{+1.56}{gain} & \result{48.74}{+5.28}{gain} & \result{55.07}{+0.72}{gain} & \hspace{0.6em}\result{43.60}{+10.00}{gain} & \result{47.75}{+15.47}{gain} & \result{22.77}{+7.20}{gain} & \result{1.66}{-0.46}{loss} & \result{14.48}{+9.95}{gain} & \result{19.21}{+4.82}{gain} & \hspace{0.6em}\result{42.87}{+4.72}{gain} \\
\rowcolor{apdrow}
\quad + StreamAPD & \result{63.41}{+4.25}{gain} & \result{86.64}{+4.84}{gain} & \result{56.11}{+12.65}{gain} & \result{63.78}{+9.44}{gain} & \hspace{0.6em}\result{43.20}{+9.60}{gain} & \result{48.91}{+16.63}{gain} & \result{19.77}{+4.20}{gain} & \result{2.13}{+0.02}{gain} & \result{11.12}{+6.59}{gain} & \result{29.60}{+15.21}{gain} & \hspace{0.6em}\result{46.52}{+8.37}{gain} \\
\rowcolor{apdrow}
\quad + StreamAPD (T=9B) & \result{61.95}{+2.79}{gain} & \result{\underline{86.76}}{+4.96}{gain} & \result{56.60}{+13.14}{gain} & \result{61.85}{+7.50}{gain} & \hspace{0.6em}\result{\textbf{60.80}}{+27.20}{gain} & \result{44.64}{+12.37}{gain} & \result{20.90}{+5.33}{gain} & \result{2.02}{-0.10}{loss} & \result{17.11}{+12.58}{gain} & \result{\underline{30.96}}{+16.57}{gain} & \hspace{0.6em}\result{48.20}{+10.05}{gain} \\

\bottomrule
\end{tabular}%
}
\endgroup
\end{table*}

Table~\ref{tab:main_results} presents the main results across all nine streaming video benchmarks. 
Directly applying offline MLLMs to streaming scenarios leaves a clear performance gap, with Overall scores ranging from 33.56 to 43.92. 
Equipping Qwen3-VL-8B, Qwen3.5-9B, and Qwen3.5-4B with StreamAgent substantially narrows this gap, raising their Overall scores to 49.18 (+6.83), 48.08 (+12.38), and 42.87 (+4.72), respectively. 
Distilling this guidance into the base models via StreamAPD further boosts Overall performance to \textbf{49.99} (+7.63), \textbf{48.84} (+13.13), and \textbf{46.52} (+8.37), with benchmark gains reaching up to +13.47 on OVBench, +28.40 on SB-Pro, and +22.20 on IPIBench. 

Notably, while most online streaming baselines exhibit a sharp imbalance between perception/memory and proactive tasks, our compact 4B model adapted with StreamAPD (46.52, and 48.20 with the 9B teacher) performs strongly across both dimensions, outperforming all compared 3B--9B offline baselines (up to 43.92) and 3B--8B online streaming MLLMs (up to 42.70), including ThinkStream-3B (25.60) trained on the same data source.

\paragraph{Addressing intent and proactive mismatches unlocks strong streaming capabilities.}
StreamAgent delivers consistent improvements across all three backbones and both task dimensions. 
In Perception \& Memory, prioritizing the current clip via the Evidence Sufficiency Check before on-demand historical retrieval improves all 12 evaluations across models and benchmarks (e.g., +9.88 on OVBench and +6.27 on ODVBench for Qwen3.5-9B).

In Proactive Response, our Proactive Monitoring mechanism resolves the ``always speak'' bias of offline models, boosting SB-Pro by +10.00 to +25.20 points, PhoStream by +10.81 to +15.47 points, and SPOT by +9.95 to +15.21 points. 
On ViSpeak, the gains are more moderate (+1.49 on Qwen3.5-9B and +0.49 on Qwen3-VL-8B), because many target events start at the very beginning of the clip (favoring models that answer immediately without waiting) and the evaluation stops right after the first response without penalizing subsequent repetitive responses. 

Overall, these results demonstrate that explicitly addressing \textit{Intent Mismatch} and \textit{Proactive Mismatch} is key to unlocking the streaming potential of offline MLLMs.

\paragraph{StreamAPD matches or surpasses its StreamAgent teacher with end-to-end inference.}
By distilling guidance from StreamAgent into the base model, StreamAPD eliminates multi-step agent calls at inference while outperforming its teacher in 10 of the 12 Perception \& Memory evaluations (e.g., improving Qwen3.5-4B by +7.37 on OVBench and +8.71 on ODVBench, and reaching \textbf{88.36} on SB-Real and \textbf{66.33} on OVO-Bench with Qwen3.5-9B). 
It also achieves substantial further gains on IPIBench, exceeding StreamAgent by +8.19, +13.28, and +10.39 points across the three backbones. 

Moreover, on Qwen3.5-4B, replacing the 4B self-teacher with the 9B teacher improves six of the ten metrics and raises the Overall score from 46.52 to 48.20, despite lower scores on OVO-Bench, ODVBench, and PhoStream. 
Specifically, the 9B-distilled model improves event recall on OVO-Bench ($\text{BW}^*$) and true hazard recall on ODVBench, while the overall drops come from the 9B teacher itself being less conservative on abstention (HLD) and negative driving scenes (Risk Prediction). 
On PhoStream, the drop comes from Forward queries: the 9B-distilled model is better at staying silent after answering, but PhoStream's protocol does not penalize repeated outputs and lets later answers recover from early ones. 

\subsection{Ablation Studies}

\begin{table}[!htbp]
\centering
\begin{minipage}[t]{0.48\textwidth}
\vspace{0pt}
\footnotesize
  \caption{Ablation of StreamAgent immediate answering on Qwen3.5-9B across OVO-Bench ($\text{BW}^*$: Backward excluding HLD~\cite{wu2026streamopd}; RT: Real-Time; FW: Forward) and SB-Real.}
  \label{tab:streamagent_ablation}
  
  \centering
  \definecolor{apdrow}{HTML}{E8F5EF}
  \providecommand{\Xhline}[1]{\noalign{\hrule height #1}}
  \setlength{\tabcolsep}{4.8pt}
  \renewcommand{\arraystretch}{1.15}
  \maxsizebox{\linewidth}{!}{%
  \begin{tabular}{l|ccccc}
    \Xhline{1pt}
    \textbf{Visual Context} & $\textbf{BW}^*$ & \textbf{RT} & \textbf{FW} & \textbf{Avg} & \textbf{SB-Real} \\
    \Xhline{0.5pt}
    Whole Video & \underline{67.29} & 74.00 & \textbf{54.99} & \underline{61.24} & \underline{84.76} \\
    Current Clip Only & 57.84 & \textbf{82.29} & 42.49 & 59.76 & 84.24 \\
    \rowcolor{apdrow}
    \textbf{StreamAgent (ours)} & \textbf{67.46} & \underline{81.94} & \underline{54.91} & \textbf{64.13} & \textbf{86.60} \\
    \Xhline{1pt}
  \end{tabular}}%
\end{minipage}%
\hfill
\begin{minipage}[t]{0.48\textwidth}
\vspace{0pt}
\footnotesize
  \caption{Ablation of StreamAgent proactive components on Qwen3.5-9B across SB-Pro, PhoStream, and SPOT (T-F1@5).}
  \label{tab:streamagent_proactive_ablation}
  \centering
  \definecolor{apdrow}{HTML}{E8F5EF}
  \providecommand{\Xhline}[1]{\noalign{\hrule height #1}}
  \providecommand{\cmark}{\ding{52}}
  \setlength{\tabcolsep}{7.2pt}
  \renewcommand{\arraystretch}{1.15}
  \maxsizebox{\linewidth}{!}{%
  \begin{tabular}{cc|cccc}
    \Xhline{1pt}
    \textbf{Readiness} & \textbf{Review} & \textbf{SB-Pro} & \textbf{Pho-FW} & \textbf{Pho-Avg} & \textbf{SPOT} \\
    \Xhline{0.5pt}
           &        & 27.20 & 5.74  & 36.77 & 3.76 \\
    \cmark &        & \textbf{52.40} & \textbf{31.98} & \textbf{48.64} & \underline{13.10} \\
    \rowcolor{apdrow}
    \cmark & \cmark & \textbf{52.40} & \underline{29.88} & \underline{47.58} & \textbf{18.96} \\
    \Xhline{1pt}
  \end{tabular}}%
\end{minipage}%
\end{table}

\paragraph{Immediate answering in StreamAgent.}
Table~\ref{tab:streamagent_ablation} ablates the evidence selection strategy of StreamAgent for immediate answering on Qwen3.5-9B, reflecting the perception and memory trade-off observed in SimpleStream~\cite{shen2026simplebaselinestreamingvideo}. 
Directly feeding the whole video (Row 1) preserves historical context for $\text{BW}^*$ and Forward but distracts Real-Time perception, while using only the current clip (Row 2) boosts Real-Time perception at the expense of $\text{BW}^*$ and Forward. 
By prioritizing the current clip and retrieving history on demand, StreamAgent (Row 3) reconciles both needs and achieves the best overall performance on OVO-Bench (64.13) and SB-Real (86.60).

\paragraph{Proactive monitoring in StreamAgent.}
As shown in Table~\ref{tab:streamagent_proactive_ablation}, without Readiness Check, the baseline model responds prematurely to future queries and performs poorly across all three proactive benchmarks. 
Enabling Readiness Check allows the model to wait until the target visual condition appears, substantially boosting SB-Pro, PhoStream, and SPOT. 
For continuous monitoring after an initial answer, adding Response Review suppresses duplicate outputs to ongoing events across adjacent timestamps, further raising SPOT from 13.10 to 18.96 (with a minor trade-off on PhoStream Forward as discussed in Section~\ref{subsec:main_results}).

\begin{wraptable}{r}{0.48\textwidth}
\vspace{-7pt}
\footnotesize
  \caption{Ablation of the StreamAPD training objective on Qwen3.5-9B across OVO-Bench, SB-Real, SB-Pro, and IPIBench.}
  \label{tab:streamapd_objective_ablation}
  \centering
  \definecolor{apdrow}{HTML}{E8F5EF}
  \providecommand{\Xhline}[1]{\noalign{\hrule height #1}}
  \setlength{\tabcolsep}{7.2pt}
  \renewcommand{\arraystretch}{1.15}
  \maxsizebox{\linewidth}{!}{%
  \begin{tabular}{l|cccc}
    \Xhline{1pt}
    \textbf{Objective} & \textbf{OVO} & \textbf{SB-Real} & \textbf{SB-Pro} & \textbf{IPIBench} \\
    \Xhline{0.5pt}
    Baseline & 61.24 & 84.76 & 27.20 & 8.89 \\
    w/o $\mathcal{L}_{\text{CE}}$ & 62.44 & 85.08 & 33.20 & 8.54 \\
    w/o $\mathcal{L}_{\text{distill}}$ & 0.00 & 0.00 & 0.00 & 22.36 \\
    \Xhline{0.5pt}
    Agent-SFT & \textbf{66.36} & 88.08 & \underline{54.40} & 30.72 \\
    Forward KL & 65.15 & \textbf{88.52} & 47.60 & \underline{31.20} \\
    Reverse KL & 65.19 & \textbf{88.52} & \textbf{55.60} & \textbf{31.29} \\
    JSD & \underline{66.33} & \underline{88.36} & \textbf{55.60} & 31.09 \\
    \Xhline{1pt}
  \end{tabular}}%
\end{wraptable}

\paragraph{StreamAPD training objective.}
We ablate the training objective of StreamAPD on Qwen3.5-9B in Table~\ref{tab:streamapd_objective_ablation}. 
Training only with response distillation ($\text{w/o }\mathcal{L}_{\text{CE}}$) improves standard QA over the baseline, but performs poorly on proactive tasks. 
Conversely, supervising only the newly added decision tokens ($\text{w/o }\mathcal{L}_{\text{distill}}$) raises IPIBench from 8.89 to 22.36, but without continuation supervision after \texttt{</Response>}, the model outputs empty answers on OVO-Bench, SB-Real, and SB-Pro. 
Joint optimization resolves both issues. 

Comparing the supervision forms, both sequence-level answer imitation (Agent-SFT) and token-level distribution distillation (Forward KL, Reverse KL, and JSD) bring consistent gains across all four benchmarks, showing that transferring StreamAgent's decisions and evidence-conditioned answers is effective across different distillation objectives. 
In particular, Agent-SFT already matches JSD on OVO-Bench, while Reverse KL and JSD achieve higher scores on SB-Real, SB-Pro, and IPIBench. 

Furthermore, through analyzing responses on IPIBench Proactive Timing, we find that JSD reduces premature responses from 329 to 218 and increases on-time responses from 529 to 584 compared to Agent-SFT, indicating that distilling soft distributions on student rollouts may provide better response timing control.

\subsection{Understanding StreamAPD}

\begin{figure}[!htbp]
\centering
\begin{minipage}[t]{0.48\textwidth}
\vspace{0pt}
\centering
\includegraphics[width=\columnwidth]{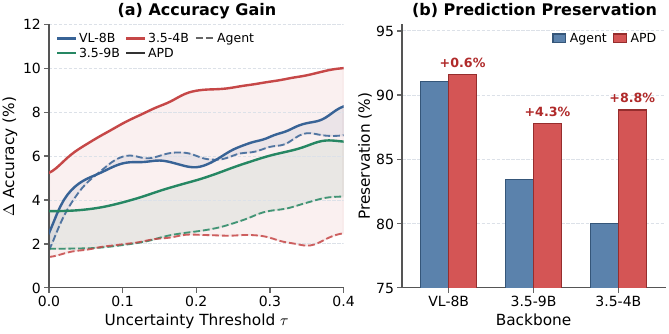}
\caption{Analysis on perception and memory tasks. (a) Accuracy gain over the backbone across uncertainty thresholds $\tau$. (b) Prediction preservation on questions initially answered correctly.}
\label{fig:streamapd_calibration}
\end{minipage}%
\hfill
\begin{minipage}[t]{0.48\textwidth}
\vspace{0pt}
\centering
\includegraphics[width=\linewidth]{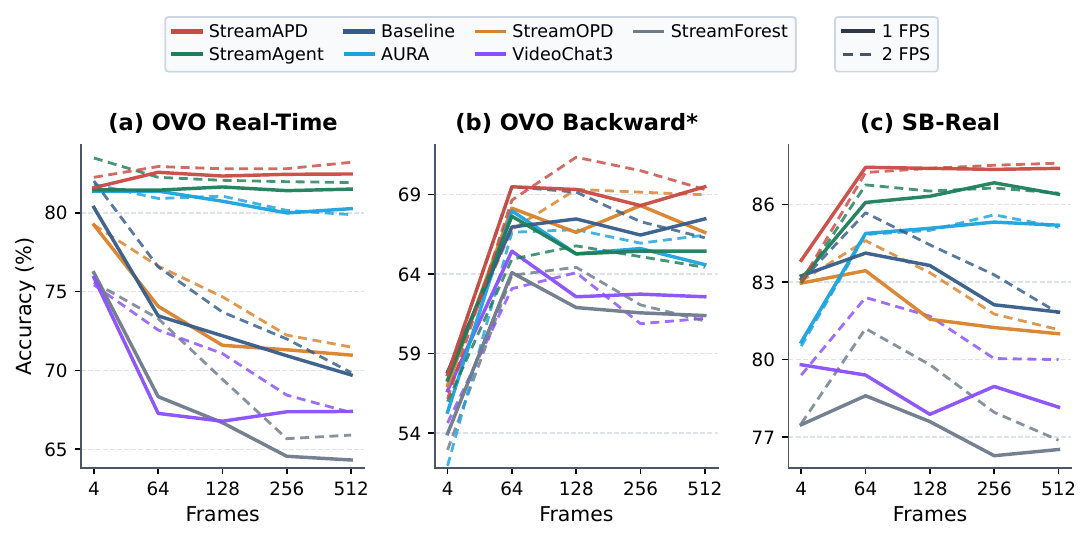}
\caption{Scaling analysis across window lengths (4--512 frames) and frame rates (1 and 2 FPS) for (a) OVO-Bench Real-Time, (b) OVO-Bench Backward$^*$ (excluding HLD), and (c) SB-Real.}
\label{fig:window_ablation}
\end{minipage}%
\end{figure}

\paragraph{Correcting uncertain predictions while preserving correct ones.}

To understand why StreamAPD outperforms StreamAgent on Perception \& Memory tasks, we examine both where the gains come from and how the two methods affect initially correct backbone predictions (Figure~\ref{fig:streamapd_calibration}). 

First, we measure the backbone's prediction uncertainty by the normalized entropy over the answer options and evaluate subsets of MCQs in OVO-Bench and SB-Real filtered by an uncertainty threshold $\tau$. 
As shown in Figure~\ref{fig:streamapd_calibration}(a), both methods achieve larger accuracy gains on subsets with higher backbone uncertainty. 
Our case analysis reveals that these uncertain errors largely stem from \textit{Intent Mismatch}, where multiple options appear across the video while only one matches the current moment; both StreamAgent and StreamAPD resolve this ambiguity by suppressing distraction from earlier frames. 

Second, on questions initially answered correctly by the backbone, StreamAPD achieves consistently higher prediction preservation than StreamAgent across all three backbones (up to +8.8 points on Qwen3.5-4B; Figure~\ref{fig:streamapd_calibration}(b)). 
By retaining the full visual window at inference, StreamAPD avoids the frame filtering and multi-step decision errors of StreamAgent, while primarily updating uncertain predictions and leaving confident ones largely intact~\cite{xu2026tiptokenimportanceonpolicy,lee2026seadcompetenceawareonpolicydistillation,shao2026tokenlevelanalysissampledtokenreversekl}.

\begin{wraptable}{r}{0.48\textwidth}
\vspace{-7pt}
\footnotesize
  \caption{Performance comparison (\%) across the three task dimensions of IPIBench. \textbf{Bold} indicates the best result, and \underline{underline} indicates the second best in each group.}
  \label{tab:ipi_subtasks}
  \centering
  \definecolor{apdrow}{HTML}{E8F5EF}
  \providecommand{\Xhline}[1]{\noalign{\hrule height #1}}
  \setlength{\tabcolsep}{4.2pt}
  \renewcommand{\arraystretch}{1.15}
  \maxsizebox{\linewidth}{!}{%
  \begin{tabular}{l|cccc}
    \Xhline{1pt}
    \textbf{Method} & \textbf{Monitoring} & \textbf{Management} & \textbf{Interleaved} & \textbf{Avg} \\
    \Xhline{0.5pt}
    Qwen3-VL-8B & 27.74 & 10.24 & \underline{24.35} & 20.77 \\
    \quad + StreamAgent & \underline{33.76} & \underline{12.82} & 17.79 & \underline{21.46} \\
    \rowcolor{apdrow}
    \quad + StreamAPD & \textbf{39.89} & \textbf{20.01} & \textbf{29.04} & \textbf{29.65} \\
    \Xhline{0.5pt}
    Qwen3.5-9B & 5.15  & 5.09  & 16.43 & 8.89 \\
    \quad + StreamAgent & \underline{21.58} & \underline{12.79} & \underline{19.07} & \underline{17.81} \\
    \rowcolor{apdrow}
    \quad + StreamAPD & \textbf{38.36} & \textbf{27.46} & \textbf{27.44} & \textbf{31.09} \\
    \Xhline{0.5pt}
    Qwen3.5-4B & 16.64 & 9.02  & \underline{17.50} & 14.39 \\
    \quad + StreamAgent & \underline{24.82} & \underline{17.85} & 14.96 & \underline{19.21} \\
    \rowcolor{apdrow}
    \quad + StreamAPD & \textbf{35.65} & \textbf{24.04} & \textbf{29.12} & \textbf{29.60} \\
    \Xhline{1pt}
  \end{tabular}}%
\end{wraptable}

\paragraph{Generalization to multi-turn proactive interaction.}
Although our training data consists of independent requests without interdependent multi-turn dialogues, StreamAPD generalizes well to multi-turn and multi-response streaming interactions on PhoStream, SPOT-Bench, and IPIBench, outperforming AURA-8B and JoyAI-8B on SPOT-Bench and IPIBench, which are explicitly trained on multi-turn streaming dialogues.
Taking IPIBench as an example, Table~\ref{tab:ipi_subtasks} breaks down performance into proactive monitoring, task management, and interleaved reactive--proactive interaction.
StreamAPD surpasses StreamAgent in all three dimensions on every backbone, raising the IPIBench average by 8.19--13.28 points.

Inspecting StreamAgent's execution traces reveals two recurring failure modes in its sequential pipeline at inference: first, after the Readiness Check decides to respond, the separate answer generation call can still output silence and cancel a valid response; second, when monitoring recurring or concurrent events, the external Response Review often mistakes a new occurrence with the same notification format for a duplicate and blocks it.

By unifying response decisions and answer generation in an end-to-end manner without external review, StreamAPD avoids these sequential execution losses while preserving the base model's multi-turn instruction-following capability.

\paragraph{Robustness to extended visual context.}

We evaluate Qwen3.5-9B (Baseline, StreamAgent, and StreamAPD) and online MLLMs across 4 to 512 frames at 1 and 2 FPS in Figure~\ref{fig:window_ablation} (with frame long edges capped at 720 pixels). 

On OVO-Bench Real-Time (Figure~\ref{fig:window_ablation}(a)), expanding the window from 4 to 512 frames causes the baseline and most online MLLMs to drop by 7.8--12.2 points due to historical distraction (leaving their 2 FPS curves generally above 1 FPS at the same frame count), while StreamAgent and StreamAPD suppress this distraction and surpass the baseline by +12.06 and +13.34 points at 512 frames (2 FPS). 

On OVO-Bench Backward$^*$ and SB-Real (Figure~\ref{fig:window_ablation}(b, c)), extending history from 4 frames to 64s (64 frames at 1 FPS or 128 frames at 2 FPS) brings clear gains, but scaling to 512 frames exposes trade-offs in existing methods (e.g., AURA drops on 1 FPS Backward$^*$ and StreamAgent degrades on 2 FPS Backward$^*$). 
In contrast, StreamAPD retains the full window and benefits from both longer histories and denser sampling, leading all three tasks across 128--512 frames (with 2 FPS peak scores of 83.21, 71.34, and 87.60). 

Notably, StreamAPD processes the exact same unpruned frames as the baseline at inference yet avoids its long-window degradation, indicating that the base model is already capable of perceiving extended contexts and that the degradation stems primarily from \textit{Intent Mismatch}.

\subsection{Capability Preservation and Efficiency}

\noindent
\begin{minipage}[t]{0.48\textwidth}
\vspace{0pt}
\noindent\textbf{Preservation of offline video understanding.}\newline
Using lmms-eval~\cite{zhang2024lmmsevalrealitycheckevaluation}, we further evaluate the StreamAPD models on four standard offline video benchmarks: Video-MME~\cite{videomme}, LVBench~\cite{wang2024lvbench}, MLVU~\cite{zhou2024mlvu}, and Video-MMMU~\cite{videommmu}. 
As shown in Table~\ref{tab:offline_retention}, across all 12 evaluations on the three backbones, performance drops by at most 1.00 point and several benchmarks show improvements (e.g., $+1.89$ points on Video-MMMU for Qwen3.5-9B), demonstrating that our adaptation enhances streaming interaction while preserving general offline video understanding.
\end{minipage}\hfill
\begin{minipage}[t]{0.48\textwidth}
\vspace{0pt}
\captionsetup{type=table}
\captionsetup{position=top,skip=4pt}
\centering
\caption{Offline video understanding performance (\%) of StreamAPD across four standard benchmarks. Numbers in parentheses denote changes relative to the original backbone.}
\label{tab:offline_retention}
\footnotesize
\setlength{\tabcolsep}{3.2pt}
\renewcommand{\arraystretch}{1.15}
\maxsizebox{\linewidth}{!}{%
\begin{tabular}{@{}lcccc@{}}
\toprule
\textbf{Model} & \textbf{Video-MME} & \textbf{LVBench} & \textbf{MLVU} & \textbf{Video-MMMU} \\
\midrule
Qwen3-VL-8B & 70.52 (-0.93) & 57.26 (-0.71) & 75.99 (-0.44) & 62.56 (+0.89) \\
Qwen3.5-9B  & 73.41 (-0.41) & 59.78 (-0.26) & 78.89 (+0.07) & 54.78 (+1.89) \\
Qwen3.5-4B  & 69.33 (-1.00) & 45.38 (-0.90) & 72.55 (+0.55) & 54.22 (-0.67) \\
\bottomrule
\end{tabular}%
}
\par\vspace{10pt}
\footnotesize
  \caption{Inference latency (ms) and speedup comparison on Qwen3.5-9B across multi-turn interactions on IPIBench.}
  \label{tab:inference_efficiency}
  \centering
  \definecolor{apdrow}{HTML}{E8F5EF}
  \providecommand{\Xhline}[1]{\noalign{\hrule height #1}}
  \setlength{\tabcolsep}{5.2pt}
  \renewcommand{\arraystretch}{1.15}
  \maxsizebox{\linewidth}{!}{%
  \begin{tabular}{l|ccccc}
    \Xhline{1pt}
    \textbf{Method} & \textbf{Calls/Step} & \textbf{Silent} & \textbf{Response} & \textbf{Overall} & \textbf{Speedup} \\
    \Xhline{0.5pt}
    StreamAgent & 1.95 & 355.2 & 452.9 & 376.6 & 1.00$\times$ \\
    \rowcolor{apdrow}
    \textbf{StreamAPD} & \textbf{1.00} & \textbf{166.7} & \textbf{169.9} & \textbf{167.4} & \textbf{2.25$\times$} \\
    \Xhline{1pt}
  \end{tabular}}%
\end{minipage}
\par\vspace{8pt}
\noindent\textbf{Inference efficiency.}\enspace
We evaluate the inference efficiency of StreamAgent and StreamAPD on Qwen3.5-9B on IPIBench using vLLM~\cite{kwon2023efficient} 
(Table~\ref{tab:inference_efficiency}). 
Because StreamAgent runs multiple agent stages with different prompts and frame subsets at each step, it incurs repeated model calls and limits prefix-cache reuse. 
In contrast, StreamAPD internalizes this multi-step behavior into an end-to-end manner with a consistent input format that is naturally compatible with prefix KV caching, achieving a 2.25$\times$ overall speedup (2.67$\times$ on response steps) and enabling efficient real-time deployment.

\section{Conclusion}
\label{sec:conclusion}

In this paper, we reveal that the gap between offline video understanding and streaming interaction stems mainly from two behavioral mismatches: \textit{Intent Mismatch} and \textit{Proactive Mismatch}. 
To address both mismatches, we first introduce \textbf{StreamAgent}, a training-free framework that guides offline MLLMs through adaptive evidence selection and proactive response control. 
To avoid the overhead and intermediate errors of multi-step inference, we further propose \textbf{StreamAPD}, a self-supervised agentic policy distillation paradigm that uses StreamAgent on the same base model as a teacher to internalize its behavior without architectural changes or specific annotation designs. 
Experiments across nine streaming benchmarks and three backbones show that StreamAPD matches or surpasses StreamAgent and outperforms existing online MLLMs, enabling the adapted model to simultaneously handle real-time perception, retrospective understanding, and proactive response over extended visual windows while preserving its offline video capabilities.
{\small
\bibliographystyle{ieeenat_fullname}
\bibliography{main}}

\begin{thebibliography}{79}
\providecommand{\natexlab}[1]{#1}
\providecommand{\url}[1]{\texttt{#1}}
\expandafter\ifx\csname urlstyle\endcsname\relax
  \providecommand{\doi}[1]{doi: #1}\else
  \providecommand{\doi}{doi: \begingroup \urlstyle{rm}\Url}\fi

\bibitem[Agarwal et~al.(2024)Agarwal, Vieillard, Zhou, Stanczyk, Ramos, Geist, and Bachem]{agarwal2024onpolicydistillationlanguagemodels}
Rishabh Agarwal, Nino Vieillard, Yongchao Zhou, Piotr Stanczyk, Sabela Ramos, Matthieu Geist, and Olivier Bachem.
\newblock On-policy distillation of language models: Learning from self-generated mistakes, 2024.

\bibitem[Azad et~al.(2026)Azad, Vineet, and Rawat]{azad2026streamreadylearninganswerlong}
Shehreen Azad, Vibhav Vineet, and Yogesh~Singh Rawat.
\newblock Streamready: Learning what to answer and when in long streaming videos, 2026.

\bibitem[Bai et~al.(2025{\natexlab{a}})Bai, Cai, Chen, et~al.]{bai2025qwen3vltechnicalreport}
Shuai Bai, Yuxuan Cai, Ruizhe Chen, et~al.
\newblock Qwen3-vl technical report, 2025{\natexlab{a}}.

\bibitem[Bai et~al.(2025{\natexlab{b}})Bai, Chen, Liu, Wang, Ge, Song, Dang, Wang, Wang, Tang, Zhong, Zhu, Yang, Li, Wan, Wang, Ding, Fu, Xu, Ye, Zhang, Xie, Cheng, Zhang, Yang, Xu, and Lin]{bai2025qwen25vltechnicalreport}
Shuai Bai, Keqin Chen, Xuejing Liu, Jialin Wang, Wenbin Ge, Sibo Song, Kai Dang, Peng Wang, Shijie Wang, Jun Tang, Humen Zhong, Yuanzhi Zhu, Mingkun Yang, Zhaohai Li, Jianqiang Wan, Pengfei Wang, Wei Ding, Zheren Fu, Yiheng Xu, Jiabo Ye, Xi Zhang, Tianbao Xie, Zesen Cheng, Hang Zhang, Zhibo Yang, Haiyang Xu, and Junyang Lin.
\newblock Qwen2.5-vl technical report, 2025{\natexlab{b}}.

\bibitem[Chatterjee et~al.(2026)Chatterjee, Pang, Sener, Song, and Yao]{chatterjee2026spot}
Dibyadip Chatterjee, Zhanzhong Pang, Fadime Sener, Yale Song, and Angela Yao.
\newblock Don't pause! every prediction matters in a streaming video.
\newblock \emph{arXiv preprint arXiv:2604.24317}, 2026.

\bibitem[Chen et~al.(2025)Chen, Bai, Wang, Bai, Dai, Lu, and Zhang]{chen2025streamkvstreamingvideoquestionanswering}
Yilong Chen, Xiang Bai, Zhibin Wang, Chengyu Bai, Yuhan Dai, Ming Lu, and Shanghang Zhang.
\newblock Streamkv: Streaming video question-answering with segment-based kv cache retrieval and compression, 2025.

\bibitem[Chen et~al.(2026)Chen, Yu, Wang, Wang, Cao, Tang, Chen, and Gu]{chen2026flashbackknowingrememberstreaming}
Yi Chen, MingMing Yu, Rui-Qi Wang, Boran Wang, Xiaohang Cao, Chu Tang, Jingmin Chen, and Jie Gu.
\newblock Flashback: Knowing when to remember in streaming vision-language models, 2026.

\bibitem[Du et~al.(2026)Du, Wan, Guan, Chen, Jiang, and Jiang]{du2026liveopsdonpolicyselfdistillationproactive}
Kaixuan Du, Xin Wan, Dai Guan, Ming Chen, Xiaoxi Jiang, and Guanjun Jiang.
\newblock Live-opsd: On-policy self-distillation for proactive streaming large video models, 2026.

\bibitem[Fu et~al.(2025{\natexlab{a}})Fu, Dai, Luo, Li, Ren, Zhang, Wang, Zhou, Shen, Zhang, Chen, Li, Lin, Zhao, Li, Xu, Zheng, Chen, Shan, He, and Sun]{videomme}
Chaoyou Fu, Yuhan Dai, Yongdong Luo, Lei Li, Shuhuai Ren, Renrui Zhang, Zihan Wang, Chenyu Zhou, Yunhang Shen, Mengdan Zhang, Peixian Chen, Yanwei Li, Shaohui Lin, Sirui Zhao, Ke Li, Tong Xu, Xiawu Zheng, Enhong Chen, Caifeng Shan, Ran He, and Xing Sun.
\newblock Video-mme: The first-ever comprehensive evaluation benchmark of multi-modal llms in video analysis.
\newblock In \emph{2025 IEEE/CVF Conference on Computer Vision and Pattern Recognition (CVPR)}, pages 24108--24118, 2025{\natexlab{a}}.

\bibitem[Fu et~al.(2025{\natexlab{b}})Fu, Yang, Li, Peng, Lin, Wei, Hu, Xie, and Zheng]{fu2025vispeak}
Shenghao Fu, Qize Yang, Yuan-Ming Li, Yi-Xing Peng, Kun-Yu Lin, Xihan Wei, Jian-Fang Hu, Xiaohua Xie, and Wei-Shi Zheng.
\newblock Vispeak: Visual instruction feedback in streaming videos, 2025{\natexlab{b}}.

\bibitem[{Google DeepMind}(2025)]{google2025gemini}
{Google DeepMind}.
\newblock Gemini 2.5: Our most intelligent ai model, 2025.
\newblock Google Blog.

\bibitem[Gu et~al.(2026)Gu, Dong, Wei, and Huang]{gu2026minillmonpolicydistillationlarge}
Yuxian Gu, Li Dong, Furu Wei, and Minlie Huang.
\newblock Minillm: On-policy distillation of large language models, 2026.

\bibitem[Guo et~al.(2026)Guo, Chen, Zhu, Ji, Jiang, Zhong, and Zhang]{guo2026pace}
Siqi Guo, Yuxia Chen, Wenbo Zhu, Yangguang Ji, Zhenxiang Jiang, Teng Zhong, and Yu Zhang.
\newblock Pace: Plan, attend, check, and emit for training-free response timing in streaming video understanding, 2026.

\bibitem[Hou et~al.(2026)Hou, Peng, Wang, Ruan, Zhang, Zhou, Gao, Chen, Wang, Yang, Zhang, Tian, Hu, Yang, Wu, and Fan]{hou2026uniopdunifyingonpolicydistillation}
Wenjin Hou, Shangpin Peng, Weinong Wang, Zheng Ruan, Yue Zhang, Zhenglin Zhou, Mingqi Gao, Yifei Chen, Kaiqi Wang, Hongming Yang, Chengquan Zhang, Zhuotao Tian, Han Hu, Yi Yang, Fei Wu, and Hehe Fan.
\newblock Uni-opd: Unifying on-policy distillation with a dual-perspective recipe, 2026.

\bibitem[Hu et~al.(2026)Hu, Wu, Pu, Xiao, Yue, Li, Zhang, and Liu]{videommmu}
Kairui Hu, Penghao Wu, Fanyi Pu, Wang Xiao, Xiang Yue, Bo Li, Yuanhan Zhang, and Ziwei Liu.
\newblock Video-{MMMU}: Evaluating knowledge acquisition from multidisciplinary professional videos.
\newblock In \emph{Proceedings of the 64th Annual Meeting of the {A}ssociation for {C}omputational {L}inguistics (Volume 1: Long Papers)}, pages 27798--27828, San Diego, California, United States, 2026. Association for Computational Linguistics.

\bibitem[Huang et~al.(2025)Huang, Li, Li, Wang, Zeng, Liang, Wu, Chen, Li, and Wang]{huang2025ovbench}
Zhenpeng Huang, Xinhao Li, Jiaqi Li, Jing Wang, Xiangyu Zeng, Cheng Liang, Tao Wu, Xi Chen, Liang Li, and Limin Wang.
\newblock Online video understanding: Ovbench and videochat-online, 2025.

\bibitem[Hübotter et~al.(2026)Hübotter, Lübeck, Behric, Baumann, Bagatella, Marta, Hakimi, Shenfeld, Buening, Guestrin, and Krause]{hübotter2026reinforcementlearningselfdistillation}
Jonas Hübotter, Frederike Lübeck, Lejs Behric, Anton Baumann, Marco Bagatella, Daniel Marta, Ido Hakimi, Idan Shenfeld, Thomas~Kleine Buening, Carlos Guestrin, and Andreas Krause.
\newblock Reinforcement learning via self-distillation, 2026.

\bibitem[Jiang et~al.(2026)Jiang, Ge, guo chen, Wang, Jiao, Feng, Wang, and Wang]{jiang2026memento}
Hongxiang Jiang, Zengrui Ge, guo chen, Qixiong Wang, Jile Jiao, Xuetao Feng, Yuan Wang, and Yan Wang.
\newblock Memento: Toward an all-day proactive assistant for ultra-long streaming video.
\newblock In \emph{The Fourteenth International Conference on Learning Representations}, 2026.

\bibitem[Ke et~al.(2026)Ke, Wen, Li, He, and Zhang]{ke2026respectingselfuncertaintyonpolicyselfdistillation}
Junlong Ke, Zichen Wen, Weijia Li, Conghui He, and Linfeng Zhang.
\newblock Respecting self-uncertainty in on-policy self-distillation for efficient llm reasoning, 2026.

\bibitem[Kwon et~al.(2023)Kwon, Li, Zhuang, Sheng, Zheng, Yu, Gonzalez, Zhang, and Stoica]{kwon2023efficient}
Woosuk Kwon, Zhuohan Li, Siyuan Zhuang, Ying Sheng, Lianmin Zheng, Cody~Hao Yu, Joseph~E. Gonzalez, Hao Zhang, and Ion Stoica.
\newblock Efficient memory management for large language model serving with pagedattention.
\newblock In \emph{Proceedings of the ACM SIGOPS 29th Symposium on Operating Systems Principles}, 2023.

\bibitem[Lee et~al.(2026)Lee, Cheng, Wang, Ni, Sahu, Zhang, and Campbell]{lee2026seadcompetenceawareonpolicydistillation}
Chia-Hsuan Lee, Zelei Cheng, Yu Wang, Renkun Ni, Sambit Sahu, Shi-Xiong Zhang, and William Campbell.
\newblock Sead: Competence-aware on-policy distillation via entropy-guided supervision, 2026.

\bibitem[Li et~al.(2026{\natexlab{a}})Li, Chen, Song, Lei, Zhang, Yan, Pan, and Liu]{li2026ipibench}
Jinzhao Li, Yinuo Chen, Wenxuan Song, Yijia Lei, Yichi Zhang, Honglei Yan, Panwang Pan, and Miao Liu.
\newblock Ipibench: Evaluating interactive proactive intelligence of mllms under continuous streams.
\newblock \emph{arXiv preprint arXiv:2605.27074}, 2026{\natexlab{a}}.

\bibitem[Li et~al.(2026{\natexlab{b}})Li, Yin, Xu, Xu, Tan, He, Ju, Luo, and Luan]{li2026videoopdefficientposttrainingmultimodal}
Jiaze Li, Hao Yin, Haoran Xu, Boshen Xu, Wenhui Tan, Zewen He, Jianzhong Ju, Zhenbo Luo, and Jian Luan.
\newblock Video-opd: Efficient post-training of multimodal large language models for temporal video grounding via on-policy distillation, 2026{\natexlab{b}}.

\bibitem[Li et~al.(2026{\natexlab{c}})Li, Zhu, Zeng, Dong, Wu, Zhang, Yang, Ma, Zhang, Shi, Chen, Chen, Huang, Zhang, Ouyang, Sui, Yan, Xu, Wang, He, Zhang, Wang, Qiao, Wang, Liu, Chen, and Wang]{li2026videochat3fullyopenvideo}
Xinhao Li, Yuhan Zhu, Xiangyu Zeng, Yuhao Dong, Haoning Wu, Zhiqiu Zhang, Yuandong Yang, Changlian Ma, Qingyu Zhang, Yansong Shi, Xinyu Chen, Haoran Chen, Zizheng Huang, Jun Zhang, Kun Ouyang, Lin Sui, Ziang Yan, Yicheng Xu, Chenting Wang, Yinan He, Hongjie Zhang, Yi Wang, Yu Qiao, Yali Wang, Ziwei Liu, Kai Chen, and Limin Wang.
\newblock Videochat3: Fully open video mllm for efficient and generalist video understanding, 2026{\natexlab{c}}.

\bibitem[Liang et~al.(2026)Liang, Li, Chen, Zhang, Lu, and Li]{liang2026oasisondemandhierarchicalevent}
Zhijia Liang, Jiaming Li, Weikai Chen, Yanhao Zhang, Haonan Lu, and Guanbin Li.
\newblock Oasis: On-demand hierarchical event memory for streaming video reasoning, 2026.

\bibitem[Lin et~al.(2024)Lin, Fang, Chen, Wan, Luo, Li, Liu, and Sun]{lin2024streamingbench}
Junming Lin, Zheng Fang, Chi Chen, Zihao Wan, Fuwen Luo, Peng Li, Yang Liu, and Maosong Sun.
\newblock Streamingbench: Assessing the gap for mllms to achieve streaming video understanding, 2024.

\bibitem[Liu et~al.(2026)Liu, Guo, Li, Zhen, He, Ji, Ren, Zhang, Lu, and Liu]{liu2026thinkingstreamingvideo}
Zikang Liu, Longteng Guo, Handong Li, Ru Zhen, Xingjian He, Ruyi Ji, Xiaoming Ren, Yanhao Zhang, Haonan Lu, and Jing Liu.
\newblock Thinking in streaming video, 2026.

\bibitem[Lu et~al.(2026{\natexlab{a}})Lu, Bo, Chen, Li, Guo, Guan, Liu, Xu, Sun, Sun, Liu, and Li]{lu2026auraalwaysonunderstandingrealtime}
Xudong Lu, Yang Bo, Jinpeng Chen, Shuhan Li, Xintong Guo, Huankang Guan, Fang Liu, Dunyuan Xu, Peiwen Sun, Heyang Sun, Rui Liu, and Hongsheng Li.
\newblock Aura: Always-on understanding and real-time assistance via video streams, 2026{\natexlab{a}}.

\bibitem[Lu et~al.(2026{\natexlab{b}})Lu, Guan, Bo, Chen, Guo, Li, Liu, Sun, Li, Zhang, Yang, Liu, and Li]{lu2026phostream}
Xudong Lu, Huankang Guan, Yang Bo, Jinpeng Chen, Xintong Guo, Shuhan Li, Fang Liu, Peiwen Sun, Xueying Li, Wei Zhang, Xue Yang, Rui Liu, and Hongsheng Li.
\newblock Phostream: Benchmarking real-world streaming for omnimodal assistants in mobile scenarios, 2026{\natexlab{b}}.

\bibitem[Ma et~al.(2026)Ma, Tang, Guo, Han, Xu, He, Wang, Wang, Chen, Yu, and Liu]{ma2026responseg1explicitscenegraph}
Ke Ma, Jiaqi Tang, Bin Guo, Xueting Han, Ruonan Xu, Qingfeng He, Ziheng Wang, Xu Wang, Qifeng Chen, Zhiwen Yu, and Yunhao Liu.
\newblock Response-g1: Explicit scene graph modeling for proactive streaming video understanding, 2026.

\bibitem[Neupane et~al.(2026)Neupane, Bartaula, Belbase, Adhikari, Ghimire, Poudel, Bhattarai, and Paudel]{neupane2026foresightplanningfutureperception}
Ashok~Prasad Neupane, Dipan Bartaula, Ankit Belbase, Saugat Adhikari, Samip Ghimire, Saroj Poudel, Binod Bhattarai, and Danda~Pani Paudel.
\newblock Foresight: planning future perception in streaming vlms without retraining, 2026.

\bibitem[Niu et~al.(2025)Niu, Li, Miao, Ge, Zhou, He, Dong, Duan, Ding, Qian, Zhang, Zang, Cao, He, and Wang]{ovobench}
Junbo Niu, Yifei Li, Ziyang Miao, Chunjiang Ge, Yuanhang Zhou, Qihao He, Xiaoyi Dong, Haodong Duan, Shuangrui Ding, Rui Qian, Pan Zhang, Yuhang Zang, Yuhang Cao, Conghui He, and Jiaqi Wang.
\newblock Ovo-bench: How far is your video-llms from real-world online video understanding?
\newblock In \emph{2025 IEEE/CVF Conference on Computer Vision and Pattern Recognition (CVPR)}, pages 18902--18913, 2025.

\bibitem[{Qwen Team}(2026{\natexlab{a}})]{qwen2026qwen35}
{Qwen Team}.
\newblock Qwen3.5: Towards native multimodal agents, 2026{\natexlab{a}}.
\newblock Alibaba Cloud, Technical Report.

\bibitem[{Qwen Team}(2026{\natexlab{b}})]{qwen38}
{Qwen Team}.
\newblock {Qwen3.8-Max}: A new bar for coding and cowork, 2026{\natexlab{b}}.

\bibitem[Shao et~al.(2026)Shao, Zhang, Ma, Shen, Jin, Guo, Yang, Chai, Xi, Liu, Shang, Wang, Zhang, Gui, Zhang, and Huang]{shao2026tokenlevelanalysissampledtokenreversekl}
Bing Shao, Jiazheng Zhang, Long Ma, Yujiong Shen, Senjie Jin, Xin Guo, Yuming Yang, Mingxu Chai, Zhiheng Xi, Boyang Liu, Junlin Shang, Peixin Wang, Qi Zhang, Tao Gui, Qi Zhang, and Xuanjing Huang.
\newblock A token-level analysis of sampled-token reverse-kl on-policy distillation, 2026.

\bibitem[Shen et~al.(2026)Shen, Tian, Yang, and Liu]{shen2026simplebaselinestreamingvideo}
Yujiao Shen, Shulin Tian, Jingkang Yang, and Ziwei Liu.
\newblock A simple baseline for streaming video understanding, 2026.

\bibitem[Sheng et~al.(2024)Sheng, Zhang, Ye, Wu, Zhang, Zhang, Peng, Lin, and Wu]{sheng2024hybridflow}
Guangming Sheng, Chi Zhang, Zilingfeng Ye, Xibin Wu, Wang Zhang, Ru Zhang, Yanghua Peng, Haibin Lin, and Chuan Wu.
\newblock Hybridflow: A flexible and efficient rlhf framework.
\newblock \emph{arXiv preprint arXiv: 2409.19256}, 2024.

\bibitem[Shi et~al.(2026)Shi, Zhao, Jiang, Zeng, Wang, and Wang]{shi2026riverrealtimeinteractionbenchmark}
Yansong Shi, Qingsong Zhao, Tianxiang Jiang, Xiangyu Zeng, Yi Wang, and Limin Wang.
\newblock River: A real-time interaction benchmark for video llms, 2026.

\bibitem[Singh et~al.(2026)Singh, Fry, Perelman, et~al.]{singh2026openaigpt5card}
Aaditya Singh, Adam Fry, Adam Perelman, et~al.
\newblock Openai gpt-5 system card, 2026.

\bibitem[Team(2026)]{gemmateam2026gemma4technicalreport}
Gemma Team.
\newblock Gemma 4 technical report, 2026.

\bibitem[Tian et~al.(2026)Tian, Xu, Liu, Yu, Shi, Zhao, Huang, Wang, and Shen]{tian2026syncprosynchronousreasoningresponding}
Xueyun Tian, Bingbing Xu, Jiaming Liu, Jinpeng Yu, Yang Shi, Yu Zhao, Ruihua Huang, Yuanzhuo Wang, and Huawei Shen.
\newblock Syncpro: Synchronous reasoning and responding for proactive streaming video understanding, 2026.

\bibitem[Vasu et~al.(2026)Vasu, Koc, Faghri, Li, Feng, Lai, Cao, Tuzel, and Pouransari]{vasu2026vsasbenchrealtimeevaluationvisual}
Pavan Kumar~Anasosalu Vasu, Cem Koc, Fartash Faghri, Chun-Liang Li, Bo Feng, Zhengfeng Lai, Meng Cao, Oncel Tuzel, and Hadi Pouransari.
\newblock Vsas-bench: Real-time evaluation of visual streaming assistant models, 2026.

\bibitem[Wang et~al.(2026{\natexlab{a}})Wang, Li, Gao, Lin, Xu, and He]{wang2026provmemproactivememorystreaming}
Bingbing Wang, Jing Li, Han Gao, Yishi Lin, Ruifeng Xu, and Peng He.
\newblock Prov-mem: Proactive memory for streaming video question answering, 2026{\natexlab{a}}.

\bibitem[Wang et~al.(2026{\natexlab{b}})Wang, Wang, Xiao, Zhou, Pan, Wang, Xu, Wen, Ruan, Chen, and Qi]{wang2026skillsdskillconditionedselfdistillationmultiturn}
Hao Wang, Guozhi Wang, Han Xiao, Yufeng Zhou, Yue Pan, Jichao Wang, Ke Xu, Yafei Wen, Xiaohu Ruan, Xiaoxin Chen, and Honggang Qi.
\newblock Skill-sd: Skill-conditioned self-distillation for multi-turn llm agents, 2026{\natexlab{b}}.

\bibitem[Wang et~al.(2026{\natexlab{c}})Wang, Zhao, Liang, Ye, Chen, Huang, and Fu]{wang2026lookmattersonpolicyselfdistillation}
Kaishen Wang, Dongdi Zhao, Yijun Liang, Dingqiang Ye, Ruibo Chen, Heng Huang, and Di Fu.
\newblock Where to look matters: On-policy self-distillation for long-video understanding, 2026{\natexlab{c}}.

\bibitem[Wang et~al.(2026{\natexlab{d}})Wang, Jin, Hao, Chen, Liu, Ao, and Zhao]{wang2026thinkwatchingonlinestreaming}
Lu Wang, Zhuoran Jin, Yupu Hao, Yubo Chen, Kang Liu, Yulong Ao, and Jun Zhao.
\newblock Think while watching: Online streaming segment-level memory for multi-turn video reasoning in multimodal large language models, 2026{\natexlab{d}}.

\bibitem[Wang et~al.(2024)Wang, He, Hong, Cheng, Zhang, Qi, Huang, Xu, Dong, Ding, and Tang]{wang2024lvbench}
Weihan Wang, Zehai He, Wenyi Hong, Yean Cheng, Xiaohan Zhang, Ji Qi, Shiyu Huang, Bin Xu, Yuxiao Dong, Ming Ding, and Jie Tang.
\newblock Lvbench: An extreme long video understanding benchmark, 2024.

\bibitem[Wang et~al.(2025{\natexlab{a}})Wang, Gao, Gu, et~al.]{wang2025internvl35advancingopensourcemultimodal}
Weiyun Wang, Zhangwei Gao, Lixin Gu, et~al.
\newblock Internvl3.5: Advancing open-source multimodal models in versatility, reasoning, and efficiency, 2025{\natexlab{a}}.

\bibitem[Wang et~al.(2025{\natexlab{b}})Wang, Liu, Wang, Xu, Wan, Zhang, and Zhao]{wang2025mmduet2}
Yueqian Wang, Songxiang Liu, Disong Wang, Nuo Xu, Guanglu Wan, Huishuai Zhang, and Dongyan Zhao.
\newblock Mmduet2: Enhancing proactive interaction of video mllms with multi-turn reinforcement learning, 2025{\natexlab{b}}.

\bibitem[Wang et~al.(2025{\natexlab{c}})Wang, Meng, Wang, Zhang, and Zhao]{wang2025proactivevideoqa}
Yueqian Wang, Xiaojun Meng, Yifan Wang, Huishuai Zhang, and Dongyan Zhao.
\newblock Proactivevideoqa: A comprehensive benchmark evaluating proactive interactions in video large language models, 2025{\natexlab{c}}.

\bibitem[Wang et~al.(2025{\natexlab{d}})Wang, Wang, Chen, Wu, Zhao, and Zheng]{wang2025omnimmi}
Yuxuan Wang, Yueqian Wang, Bo Chen, Tong Wu, Dongyan Zhao, and Zilong Zheng.
\newblock Omnimmi: A comprehensive multi-modal interaction benchmark in streaming video contexts, 2025{\natexlab{d}}.

\bibitem[Wang et~al.(2026{\natexlab{e}})Wang, Huang, Xu, Wen, and Jiang]{wang2026videoopsdexploitingprivilegedvisual}
Ziyue Wang, Shiqi Huang, Weiwen Xu, Bihan Wen, and Xudong Jiang.
\newblock Video-opsd: Exploiting privileged visual evidence for on-policy self-distillation in video large language models, 2026{\natexlab{e}}.

\bibitem[Wen et~al.(2026)Wen, Yang, Ke, Huang, Liao, Wang, Liu, and Zhang]{wen2026evostreaming}
Zichen Wen, Boxue Yang, Junlong Ke, Jiajie Huang, Chenfei Liao, Junxi Wang, Xuyang Liu, and Linfeng Zhang.
\newblock Evostreaming: Your offline video model is a natively streaming assistant, 2026.

\bibitem[Wu et~al.(2024)Wu, Li, Chen, and Li]{wu2024longvideobenchbenchmarklongcontextinterleaved}
Haoning Wu, Dongxu Li, Bei Chen, and Junnan Li.
\newblock Longvideobench: A benchmark for long-context interleaved video-language understanding, 2024.

\bibitem[Wu et~al.(2026)Wu, Wang, Zhang, An, Yang, Wang, Zhu, Huang, Gao, and Wang]{wu2026streamopd}
Keming Wu, Baoyi Wang, Kaichen Zhang, Xiang An, Zuhao Yang, Sudong Wang, Haowei Zhu, Tingxuan Huang, Hongcheng Gao, and Bin Wang.
\newblock Streamopd: A post-training recipe with spatio-temporal cue gating for streaming video understanding, 2026.

\bibitem[Xia et~al.(2026)Xia, Chen, Zhang, Sun, and Zhou]{xia2026streamingvideoinstructiontuning}
Jiaer Xia, Peixian Chen, Mengdan Zhang, Xing Sun, and Kaiyang Zhou.
\newblock Streaming video instruction tuning, 2026.

\bibitem[Xie et~al.(2026)Xie, He, Wang, Zheng, Ye, and Wu]{xie2026fluxmemadaptivehierarchicalmemory}
Yiweng Xie, Bo He, Junke Wang, Xiangyu Zheng, Ziyi Ye, and Zuxuan Wu.
\newblock Fluxmem: Adaptive hierarchical memory for streaming video understanding, 2026.

\bibitem[Xu et~al.(2025)Xu, Guo, Hu, et~al.]{xu2025qwen3omnitechnicalreport}
Jin Xu, Zhifang Guo, Hangrui Hu, et~al.
\newblock Qwen3-omni technical report, 2025.

\bibitem[Xu et~al.(2026{\natexlab{a}})Xu, Xiao, Chen, He, Lu, and Han]{xu2026streamingvlmrealtimeunderstandinginfinite}
Ruyi Xu, Guangxuan Xiao, Yukang Chen, Liuning He, Yao Lu, and Song Han.
\newblock Streamingvlm: Real-time understanding for infinite video streams, 2026{\natexlab{a}}.

\bibitem[Xu et~al.(2026{\natexlab{b}})Xu, Zhang, Wu, He, Feng, Qiao, Gao, Zhang, Luo, and Ji]{xu2026sparesharedperceptionadaptive}
Senbin Xu, Zijun Zhang, Xinhua Wu, Li He, Jubo Feng, Li Qiao, Zhen Gao, Yan Zhang, Jixiang Luo, and Rongrong Ji.
\newblock Spare: Shared perception and adaptive retrieval of evidence for streaming video understanding, 2026{\natexlab{b}}.

\bibitem[Xu et~al.(2026{\natexlab{c}})Xu, Sang, Zhou, He, Wang, and Geramifard]{xu2026tiptokenimportanceonpolicy}
Yuanda Xu, Hejian Sang, Zhengze Zhou, Ran He, Zhipeng Wang, and Alborz Geramifard.
\newblock Tip: Token importance in on-policy distillation, 2026{\natexlab{c}}.

\bibitem[Yang et~al.(2025)Yang, Zhang, Hu, Wang, Qian, Wen, Yang, Gao, Dong, and Xu]{yang2025livestarlivestreamingassistant}
Zhenyu Yang, Kairui Zhang, Yuhang Hu, Bing Wang, Shengsheng Qian, Bin Wen, Fan Yang, Tingting Gao, Weiming Dong, and Changsheng Xu.
\newblock Livestar: Live streaming assistant for real-world online video understanding, 2025.

\bibitem[Yao et~al.(2026{\natexlab{a}})Yao, Gu, Si, Zhou, Yang, Qin, Gu, Lin, Wang, Duan, and Wang]{yao2026harnessingstreamingvideowild}
Dingyu Yao, Shuhuan Gu, Qingyi Si, Junhao Zhou, Chenxu Yang, Chuanyu Qin, Naibin Gu, Zheng Lin, Weiping Wang, Nan Duan, and Jiaqi Wang.
\newblock Harnessing streaming video in the wild, 2026{\natexlab{a}}.

\bibitem[Yao et~al.(2026{\natexlab{b}})Yao, Zhou, Yang, Qin, Zeng, Li, Hou, Liang, Wang, Tuo, Zhang, Zhu, Cao, Ye, Xie, Gu, Huang, Si, Duan, and Wang]{yao2026joyaivlinteractionrealtimevisionlanguageinteraction}
Dingyu Yao, Junhao Zhou, Chenxu Yang, Chuanyu Qin, Xiangyu Zeng, Yifei Li, Haowen Hou, Zheming Liang, Congcong Wang, Kaiwen Tuo, Jun Zhang, Yuhan Zhu, Yuhang Cao, Shenglong Ye, Shuai Xie, Shuhuan Gu, Haoyang Huang, Qingyi Si, Nan Duan, and Jiaqi Wang.
\newblock Joyai-vl-interaction: Real-time vision-language interaction intelligence, 2026{\natexlab{b}}.

\bibitem[Yao et~al.(2024)Yao, Yu, Zhang, Wang, Cui, Zhu, Cai, Li, Zhao, He, Chen, Zhou, Zou, Zhang, Hu, Zheng, Zhou, Cai, Han, Zeng, Li, Liu, and Sun]{yao2024minicpmvgpt4vlevelmllm}
Yuan Yao, Tianyu Yu, Ao Zhang, Chongyi Wang, Junbo Cui, Hongji Zhu, Tianchi Cai, Haoyu Li, Weilin Zhao, Zhihui He, Qianyu Chen, Huarong Zhou, Zhensheng Zou, Haoye Zhang, Shengding Hu, Zhi Zheng, Jie Zhou, Jie Cai, Xu Han, Guoyang Zeng, Dahai Li, Zhiyuan Liu, and Maosong Sun.
\newblock Minicpm-v: A gpt-4v level mllm on your phone, 2024.

\bibitem[Yiheng et~al.(2026)Yiheng, Xu, Shaobo, Ling, and Shijian]{yiheng2026rememstreamingvideounderstanding}
Li Yiheng, He Xu, Wang Shaobo, Shao Ling, and Lu Shijian.
\newblock Remem: Streaming video understanding with long context retention, 2026.

\bibitem[Yu et~al.(2026)Yu, Li, Zhao, Liu, Zhang, Wang, Luo, Wu, Mittal, Fredrikson, and Hu]{yu2026multirolloutonpolicydistillationpeer}
Weichen Yu, Xiaomin Li, Yizhou Zhao, Xiaoze Liu, Ruowang Zhang, Haixin Wang, Yinyi Luo, Chen~Henry Wu, Gaurav Mittal, Matt Fredrikson, and Yu Hu.
\newblock Multi-rollout on-policy distillation via peer successes and failures, 2026.

\bibitem[Yuan et~al.(2026)Yuan, Lou, Yu, Lin, Sun, Han, and Lu]{yuan2026visionopdlearningfinedetails}
Qianhao Yuan, Jie Lou, Xing Yu, Hongyu Lin, Le Sun, Xianpei Han, and Yaojie Lu.
\newblock Vision-opd: Learning to see fine details for multimodal llms via on-policy self-distillation, 2026.

\bibitem[Zeng et~al.(2025)Zeng, Qiu, Zhang, Li, Wang, Li, Yan, Tian, Tian, Zhao, Wang, and Wang]{zeng2025streamforestefficientonlinevideo}
Xiangyu Zeng, Kefan Qiu, Qingyu Zhang, Xinhao Li, Jing Wang, Jiaxin Li, Ziang Yan, Kun Tian, Meng Tian, Xinhai Zhao, Yi Wang, and Limin Wang.
\newblock Streamforest: Efficient online video understanding with persistent event memory, 2025.

\bibitem[Zeng et~al.(2026)Zeng, Yang, Zhang, Zhu, Li, Si, Yao, Ma, Chen, Chen, Shi, Zhou, Li, Zhang, Qin, Yang, Yu, Ouyang, Shao, Wei, Zhou, Gao, Wang, and Wang]{zeng2026onestreamer}
Xiangyu Zeng, Yuandong Yang, Zhiqiu Zhang, Yuhan Zhu, Xinhao Li, Qingyi Si, Dingyu Yao, Changlian Ma, Haoran Chen, Xinyu Chen, Yansong Shi, Junhao Zhou, Yifei Li, Jun Zhang, Chuanyu Qin, Chenxu Yang, Xinlei Yu, Kun Ouyang, Yuchen Shao, Qianshan Wei, Changhai Zhou, Jun Gao, Jiaqi Wang, and Limin Wang.
\newblock Onestreamer: Unifying perception, memory, and proactive response in streaming video interaction, 2026.

\bibitem[Zhang et~al.(2026{\natexlab{a}})Zhang, Lyu, Sun, Yu, Zhao, Ren, and Yan]{zhang2026latentonpolicyselfdistillation}
Guibin Zhang, Jiayang Lyu, Ran Sun, Xinlei Yu, Haoyu Zhao, Qibing Ren, and Shuicheng Yan.
\newblock Latent on-policy self-distillation, 2026{\natexlab{a}}.

\bibitem[Zhang et~al.(2026{\natexlab{b}})Zhang, Yang, Fu, Ng, and Qiu]{zhang2026hermeskvcachehierarchical}
Haowei Zhang, Shudong Yang, Jinlan Fu, See-Kiong Ng, and Xipeng Qiu.
\newblock Hermes: Kv cache as hierarchical memory for efficient streaming video understanding, 2026{\natexlab{b}}.

\bibitem[Zhang et~al.(2024)Zhang, Li, Zhang, Pu, Cahyono, Hu, Liu, Zhang, Yang, Li, and Liu]{zhang2024lmmsevalrealitycheckevaluation}
Kaichen Zhang, Bo Li, Peiyuan Zhang, Fanyi Pu, Joshua~Adrian Cahyono, Kairui Hu, Shuai Liu, Yuanhan Zhang, Jingkang Yang, Chunyuan Li, and Ziwei Liu.
\newblock Lmms-eval: Reality check on the evaluation of large multimodal models, 2024.

\bibitem[Zhang et~al.(2026{\natexlab{c}})Zhang, Li, Zhu, Wang, Wu, Yu, Chu, Lu, and Jia]{zhang2026streamarenacontinuousinteractivelonghorizon}
Xichen Zhang, Guankai Li, Yinghao Zhu, Shijian Wang, Sitong Wu, Shaozuo Yu, Meng Chu, Yuan Lu, and Jiaya Jia.
\newblock Streamarena: Toward continuous, interactive, and long-horizon agentic streaming video understanding, 2026{\natexlab{c}}.

\bibitem[Zhang et~al.(2026{\natexlab{d}})Zhang, Shi, and Yang]{zhang2026weavetimestreamearlierframes}
Yulin Zhang, Cheng Shi, and Sibei Yang.
\newblock Weavetime: Stream from earlier frames into emergent memory in videollms, 2026{\natexlab{d}}.

\bibitem[Zhao et~al.(2026)Zhao, Xie, Liu, Huang, Pang, Chen, and Grover]{zhao2026selfdistilledreasoneronpolicyselfdistillation}
Siyan Zhao, Zhihui Xie, Mengchen Liu, Jing Huang, Guan Pang, Feiyu Chen, and Aditya Grover.
\newblock Self-distilled reasoner: On-policy self-distillation for large language models, 2026.

\bibitem[Zhao et~al.(2025)Zhao, Zhang, Xie, Hu, Gan, Long, Hu, Chen, Li, Xu, Wang, Shangguan, Liang, Liu, Zhao, and Cohan]{MMVU}
Yilun Zhao, Haowei Zhang, Lujing Xie, Tongyan Hu, Guo Gan, Yitao Long, Zhiyuan Hu, Weiyuan Chen, Chuhan Li, Zhijian Xu, Chengye Wang, Ziyao Shangguan, Zhenwen Liang, Yixin Liu, Chen Zhao, and Arman Cohan.
\newblock Mmvu: Measuring expert-level multi-discipline video understanding.
\newblock In \emph{2025 IEEE/CVF Conference on Computer Vision and Pattern Recognition (CVPR)}, pages 8475--8489, 2025.

\bibitem[Zhou et~al.(2024)Zhou, Shu, Zhao, Wu, Xiao, Yang, Xiong, Zhang, Huang, and Liu]{zhou2024mlvu}
Junjie Zhou, Yan Shu, Bo Zhao, Boya Wu, Shitao Xiao, Xi Yang, Yongping Xiong, Bo Zhang, Tiejun Huang, and Zheng Liu.
\newblock Mlvu: A comprehensive benchmark for multi-task long video understanding.
\newblock \emph{arXiv preprint arXiv:2406.04264}, 2024.

\bibitem[Zhu et~al.(2025)Zhu, Wang, Chen, et~al.]{zhu2025internvl3}
Jinguo Zhu, Weiyun Wang, Zhe Chen, et~al.
\newblock Internvl3: Exploring advanced training and test-time recipes for open-source multimodal models, 2025.

\end{thebibliography}
\BeforeBeginEnvironment{tabular}{\adjustbox{max width=\linewidth}\bgroup}
\AfterEndEnvironment{tabular}{\egroup}

\clearpage
\setcounter{page}{1}
\begingroup
\def\twocolumn[#1]{\onecolumn #1}
\maketitlesupplementary
\endgroup
\appendix

\definecolor{apdrow}{HTML}{E8F5EF}
\definecolor{modeldivider}{HTML}{B7C9C0}
\providecommand{\Xhline}[1]{\noalign{\hrule height #1}}

\begingroup
\renewcommand{\topfraction}{.95}
\renewcommand{\bottomfraction}{.95}
\renewcommand{\textfraction}{.05}
\renewcommand{\floatpagefraction}{.85}
\section{Evaluation Protocols and Subtask Results}
\label{sec:supp_eval_protocols}

This section describes each benchmark, our evaluation protocol for Table~\ref{tab:main_results}, and the complete subtask results.
All models are evaluated under a unified visual-only streaming setting without auxiliary audio or ASR inputs: unless otherwise specified, offline backbones, StreamAgent, and StreamAPD use a sliding window of up to 64 recent frames at 1 FPS, while online streaming MLLMs use their official streaming interfaces and native memory mechanisms.
We adopt each benchmark's official task definitions, evaluation metrics, and scoring rubrics, using Qwen3.8-27B~\cite{qwen38} as a unified judge for open-ended grading and official rule-based evaluators otherwise.

\subsection{OVO-Bench}

\label{sec:supp_ovo}

OVO-Bench~\cite{ovobench} evaluates online video understanding across 12 subtasks in three temporal groups: Backward Tracing (BW, recalling past events), Real-Time Visual Perception (RT, understanding the ongoing scene), and Forward Active Responding (FW, responding once sufficient evidence appears).

\begin{table}[!htbp]
\centering
\footnotesize
\setlength{\tabcolsep}{2.6pt}
\renewcommand{\arraystretch}{1.05}
\caption{OVO-Bench subtask and group results. $\mathrm{BW}^{*}$ and $\mathrm{Overall}^{*}$ exclude HLD~\cite{shen2026simplebaselinestreamingvideo,wu2026streamopd}; Overall corresponds to Table~\ref{tab:main_results} (and Avg in Table~\ref{tab:streamagent_ablation}).}
\label{tab:supp_ovo}\label{tab:supp_ovo_tasks}
\resizebox{\linewidth}{!}{%
\begin{tabular}{lrrrrrrrrrrrrrrrrrr}
\toprule
 & \multicolumn{5}{c}{\textbf{Backward}} & \multicolumn{7}{c}{\textbf{Real-Time}} & \multicolumn{4}{c}{\textbf{Forward}} & \multicolumn{2}{c}{\textbf{Summary}} \\
\cmidrule(lr){2-6}\cmidrule(lr){7-13}\cmidrule(lr){14-17}\cmidrule(lr){18-19}
\textbf{Method} & EPM & ASI & HLD & BW & BW$^{*}$ & OCR & ACR & ATR & STU & FPD & OJR & RT & CRR & REC & SSR & FW & \textbf{Overall} & \textbf{Overall}$^{*}$ \\
\midrule
\multicolumn{19}{l}{\textit{Streaming video MLLMs}} \\
\midrule
ThinkStream-3B & 52.86 & 56.76 & 46.24 & 51.95 & 54.81 & 83.89 & 63.30 & 71.55 & 48.31 & 68.32 & 60.33 & 65.95 & 45.83 & 18.48 & 42.29 & 35.53 & 51.15 & 52.10 \\
AURA-8B & 58.92 & 64.86 & \textbf{56.45} & \textbf{60.08} & 61.89 & 94.63 & 82.57 & 81.90 & 71.35 & \underline{78.22} & 75.54 & 80.70 & 61.25 & 31.66 & \textbf{77.42} & \underline{56.78} & \underline{65.85} & 66.46 \\
VideoChat3-4B & 57.58 & 58.11 & 48.39 & 54.69 & 57.84 & 87.25 & 71.56 & 77.59 & 55.06 & 71.29 & 71.20 & 72.32 & 54.58 & 24.21 & 68.20 & 49.00 & 58.67 & 59.72 \\
JoyAI-8B & 61.28 & 68.92 & 32.80 & 54.33 & 65.10 & 83.89 & 68.81 & 79.31 & 57.87 & 74.26 & 76.63 & 73.46 & 52.50 & \underline{35.67} & 69.16 & 52.44 & 60.08 & 63.67 \\
StreamOPD-4B & 65.99 & 71.62 & 34.95 & 57.52 & 68.81 & 90.60 & 69.72 & 80.17 & 61.80 & 76.24 & 72.28 & 75.14 & 57.08 & 31.52 & 64.71 & 51.10 & 61.25 & 65.02 \\
StreamForest-7B & 56.90 & 63.51 & 4.84 & 41.75 & 60.21 & 73.83 & 61.47 & 71.55 & 56.74 & 64.36 & 60.33 & 64.71 & 54.17 & 24.79 & 68.68 & 49.21 & 51.89 & 58.04 \\
\midrule
\multicolumn{19}{l}{\textit{Offline video MLLMs}} \\
\midrule
Qwen2.5-VL-3B & 58.59 & 56.76 & 23.66 & 46.33 & 57.67 & 90.60 & 71.56 & 78.45 & 53.37 & 74.26 & 76.09 & 74.05 & 50.00 & 23.07 & 59.30 & 44.12 & 54.84 & 58.62 \\
Qwen2.5-VL-7B & 61.28 & 67.57 & 19.89 & 49.58 & 64.42 & 93.96 & 70.64 & 81.03 & 64.04 & 74.26 & 77.72 & 76.94 & 45.83 & 29.66 & 59.30 & 44.93 & 57.15 & 62.10 \\
Qwen3-VL-4B & 67.68 & 68.92 & 35.48 & 57.36 & 68.30 & 92.62 & 71.56 & 80.17 & 63.48 & 75.25 & 80.43 & 77.25 & 57.92 & 27.22 & 63.43 & 49.52 & 61.38 & 65.02 \\
InternVL3.5-8B & 60.61 & 62.16 & 11.29 & 44.69 & 61.38 & 83.89 & 64.22 & 76.72 & 55.62 & 72.28 & 66.85 & 69.93 & \underline{66.25} & 28.80 & 65.66 & 53.57 & 56.06 & 61.63 \\
MiniCPM-V-4.5-8B & 61.95 & 62.16 & \underline{48.92} & 57.68 & 62.06 & 83.22 & 55.05 & 77.59 & 55.62 & 75.25 & 66.85 & 68.93 & 64.17 & 26.36 & 66.30 & 52.27 & 59.63 & 61.09 \\
\midrule
\multicolumn{19}{l}{\textit{StreamAgent and StreamAPD (Ours)}} \\
\midrule
Qwen3-VL-8B & 65.66 & \underline{75.00} & 25.81 & 55.49 & 70.33 & 90.60 & 77.98 & 81.03 & 66.29 & 77.23 & 74.46 & 77.93 & 62.08 & 33.52 & 57.87 & 51.16 & 61.53 & 66.47 \\
\quad + StreamAgent & 60.94 & 70.27 & 26.88 & 52.70 & 65.61 & 93.96 & \underline{83.49} & \underline{85.34} & \underline{73.03} & \underline{78.22} & 81.52 & \underline{82.59} & \textbf{68.33} & 30.37 & 65.50 & 54.74 & 63.34 & 67.65 \\
\rowcolor{apdrow}
\quad + StreamAPD & 64.65 & \textbf{76.35} & 32.26 & 57.75 & \underline{70.50} & 94.63 & \textbf{84.40} & 79.31 & 65.17 & 74.26 & 82.61 & 80.06 & 65.83 & 34.38 & 62.96 & 54.39 & 64.07 & \underline{68.32} \\
\addlinespace[2.5pt]
Qwen3.5-9B & 64.98 & 69.59 & 29.57 & 54.72 & 67.29 & 88.59 & 65.14 & 77.59 & 62.92 & \textbf{80.20} & 69.57 & 74.00 & 64.58 & 32.66 & 67.73 & 54.99 & 61.24 & 65.43 \\
\quad + StreamAgent & 65.99 & 68.92 & 31.72 & 55.54 & 67.46 & 93.29 & 79.82 & 84.48 & \textbf{73.60} & 76.24 & \textbf{84.24} & 81.94 & \underline{66.25} & 32.81 & 65.66 & 54.91 & 64.13 & 68.10 \\
\rowcolor{apdrow}
\quad + StreamAPD & \textbf{69.02} & 72.30 & 34.95 & \underline{58.76} & \textbf{70.66} & \textbf{96.64} & \underline{83.49} & \underline{85.34} & 71.35 & \textbf{80.20} & 83.15 & \textbf{83.36} & 63.33 & \textbf{36.39} & \underline{70.91} & \textbf{56.88} & \textbf{66.33} & \textbf{70.30} \\
\addlinespace[2.5pt]
Qwen3.5-4B & 56.57 & 70.27 & 44.62 & 57.15 & 63.42 & 82.55 & 60.55 & 72.41 & 59.55 & 69.31 & 59.78 & 67.36 & 60.42 & 32.09 & 66.45 & 52.99 & 59.17 & 61.25 \\
\quad + StreamAgent & 59.26 & 62.84 & 40.86 & 54.32 & 61.05 & 92.62 & 68.81 & 83.62 & 66.85 & 67.33 & 78.80 & 76.34 & 55.83 & 28.65 & 68.36 & 50.95 & 60.54 & 62.78 \\
\rowcolor{apdrow}
\quad + StreamAPD & \underline{68.01} & 68.24 & 37.10 & 57.78 & 68.13 & 94.63 & 79.82 & \textbf{87.07} & 70.22 & 75.25 & \underline{83.70} & 81.78 & 60.00 & 26.36 & 65.66 & 50.67 & 63.41 & 66.86 \\
\rowcolor{apdrow}
\quad + StreamAPD (T=9B) & \textbf{69.02} & 70.27 & 22.58 & 53.96 & 69.65 & \underline{95.97} & \textbf{84.40} & 84.48 & 65.17 & 75.25 & 83.15 & 81.40 & 55.42 & 28.51 & 67.57 & 50.50 & 61.95 & 67.18 \\
\bottomrule
\end{tabular}%
}
\end{table}

\paragraph{Evaluation protocol.}
Each probe is evaluated at its annotated timestamp under the official multiple-choice protocol. BW, RT, and FW are the macro-averages of their subtasks, and Overall averages the three groups; following~\cite{shen2026simplebaselinestreamingvideo,wu2026streamopd}, $\mathrm{BW}^{*}$ and $\mathrm{Overall}^{*}$ exclude the Hallucination Detection (HLD) subtask.

\paragraph{Results.}
StreamAgent and StreamAPD improve over all three backbones. On Qwen3.5-9B, StreamAPD reaches \textbf{66.33} Overall (+5.09) and \textbf{70.30} $\mathrm{Overall}^{*}$ (+4.87), with RT reaching \textbf{83.36} (+9.36) and $\mathrm{BW}^{*}$ reaching \textbf{70.66} (+3.37). On Qwen3.5-4B, distilling from the 9B teacher further improves $\mathrm{BW}^{*}$ (+6.23 over the 4B backbone; +1.52 over the 4B self-teacher) and $\mathrm{Overall}^{*}$ (+5.93 over the 4B backbone; +0.32 over the 4B self-teacher), while the difference in standard Overall stems from HLD.


\subsection{StreamingBench}

\label{sec:supp_streamingbench}

StreamingBench~\cite{lin2024streamingbench} evaluates online video understanding and proactive interaction. We evaluate its two visual subsets, Real-Time Visual Understanding (SB-Real) and Proactive Output (SB-Pro).

\begin{table}[!htbp]
\centering
\footnotesize
\setlength{\tabcolsep}{5.7pt}
\renewcommand{\arraystretch}{1.05}
\caption{StreamingBench Real-Time (SB-Real) and Proactive (SB-Pro) results.}
\label{tab:supp_sb}
\begin{tabular}{lrrrrrrrrrrrr}
\toprule
 & \multicolumn{10}{c}{\textbf{SB-Real: perception and reasoning}} & \multicolumn{2}{c}{\textbf{Summary}} \\
\cmidrule(lr){2-11}\cmidrule(lr){12-13}
\textbf{Method} & OR & AR & Attr & Cnt & SU & EU & CR & TRU & CS & PR & \textbf{Overall} & \textbf{SB-Pro} \\
\midrule
\multicolumn{13}{l}{\textit{Streaming video MLLMs}} \\
\midrule
ThinkStream-3B & 82.56 & 74.79 & 80.39 & 46.63 & 71.54 & 77.02 & 68.75 & 85.98 & 78.86 & 74.07 & 75.88 & 19.60 \\
AURA-8B & 86.92 & 82.72 & 90.85 & 47.67 & 76.42 & 81.37 & 83.59 & 91.28 & 93.69 & 86.11 & 83.60 & 56.00 \\
VideoChat3-4B & 85.01 & 78.47 & 90.20 & 45.60 & 75.61 & 83.85 & 86.72 & 84.42 & 91.80 & 83.33 & 81.48 & 24.40 \\
JoyAI-8B & 85.29 & 79.60 & 86.60 & 31.09 & 69.51 & 79.50 & 85.16 & 82.55 & 88.64 & 81.48 & 78.44 & 28.00 \\
StreamOPD-4B & 90.19 & 81.02 & 90.20 & 46.11 & 78.46 & 82.61 & 85.16 & 95.64 & 91.17 & 86.11 & 84.24 & 37.60 \\
StreamForest-7B & 82.02 & 69.12 & 83.66 & \textbf{56.99} & 70.33 & 75.16 & 80.47 & 77.88 & 80.44 & 74.07 & 75.72 & 20.80 \\
\midrule
\multicolumn{13}{l}{\textit{Offline video MLLMs}} \\
\midrule
Qwen2.5-VL-3B & 88.83 & 71.67 & 86.93 & 41.45 & 71.14 & 78.88 & 75.00 & 91.28 & 88.01 & 76.85 & 79.12 & 20.80 \\
Qwen2.5-VL-7B & 90.74 & 78.75 & 88.56 & 49.74 & 79.27 & 81.99 & 78.91 & 94.70 & 91.80 & 82.41 & 83.60 & 36.40 \\
Qwen3-VL-4B & 88.83 & 77.62 & 89.54 & 48.70 & 77.24 & 81.99 & 79.69 & 94.39 & 93.38 & 85.19 & 83.32 & 41.20 \\
InternVL3.5-8B & 85.01 & 72.80 & 88.89 & 51.81 & 73.58 & 82.61 & 80.47 & 84.42 & 86.75 & 81.48 & 79.68 & 34.40 \\
MiniCPM-V-4.5-8B & 85.56 & 79.60 & 86.93 & 47.67 & 68.70 & 80.12 & 82.81 & 92.21 & 88.33 & 80.56 & 80.80 & 32.00 \\
\midrule
\multicolumn{13}{l}{\textit{StreamAgent and StreamAPD (Ours)}} \\
\midrule
Qwen3-VL-8B & 88.56 & 77.34 & 89.87 & 51.81 & 75.61 & 80.12 & 82.81 & 92.83 & 93.69 & \textbf{87.96} & 83.36 & 40.80 \\
\quad + StreamAgent & 89.10 & 81.87 & 92.81 & 51.81 & 80.08 & 80.12 & 77.34 & 95.64 & \textbf{95.90} & \underline{87.04} & 85.20 & \underline{58.00} \\
\rowcolor{apdrow}
\quad + StreamAPD & 88.28 & 82.44 & 92.48 & 49.74 & 80.08 & 82.61 & 80.47 & 94.70 & \underline{94.95} & \underline{87.04} & 85.04 & 55.20 \\
\addlinespace[2.5pt]
Qwen3.5-9B & 89.92 & 81.87 & 88.24 & 50.78 & 78.46 & \underline{85.09} & \underline{88.28} & 95.02 & 91.17 & \textbf{87.96} & 84.76 & 27.20 \\
\quad + StreamAgent & 91.01 & \underline{86.40} & \underline{93.46} & 49.22 & 82.11 & 83.85 & \textbf{89.06} & 95.33 & 94.32 & 82.41 & 86.60 & 52.40 \\
\rowcolor{apdrow}
\quad + StreamAPD & \textbf{94.28} & \textbf{87.82} & \textbf{93.79} & \underline{52.85} & \textbf{83.74} & \underline{85.09} & \textbf{89.06} & \underline{96.88} & \textbf{95.90} & 85.19 & \textbf{88.36} & 55.60 \\
\addlinespace[2.5pt]
Qwen3.5-4B & 87.74 & 78.47 & 86.27 & 46.63 & 74.80 & 78.88 & 85.94 & 92.52 & 89.91 & 82.41 & 81.80 & 33.60 \\
\quad + StreamAgent & 88.01 & 83.29 & 91.18 & 43.01 & 76.83 & 78.88 & 85.16 & 95.02 & 91.80 & 77.78 & 83.36 & 43.60 \\
\rowcolor{apdrow}
\quad + StreamAPD & \underline{91.83} & \underline{86.40} & 93.14 & 47.67 & 82.11 & \underline{85.09} & 85.94 & \underline{96.88} & 93.06 & 85.19 & 86.64 & 43.20 \\
\rowcolor{apdrow}
\quad + StreamAPD (T=9B) & 91.28 & 85.84 & 92.16 & 49.22 & \underline{82.52} & \textbf{86.34} & 86.72 & \textbf{97.20} & 93.38 & 86.11 & \underline{86.76} & \textbf{60.80} \\
\bottomrule
\end{tabular}
\end{table}

\paragraph{Evaluation protocol.}
Following the official scoring protocol, SB-Real evaluates multiple-choice QA at each query timestamp and reports question-level accuracy as Overall. On SB-Pro, models observe the stream at 1 Hz after each request, and the first response is marked correct if it falls within $\pm 2\text{s}$ of the ground-truth timestamp and matches the target answer. Offline baselines use the official two-stage readiness prompt, while StreamAgent and StreamAPD use their own proactive decision modules.

\paragraph{Results.}
StreamAPD improves both subsets across all three backbones. On Qwen3.5-9B, it reaches \textbf{88.36} on SB-Real (+3.60) and gains +28.40 on SB-Pro. Distilling the 9B teacher into Qwen3.5-4B further boosts SB-Pro to \textbf{60.80} (+27.20 over the 4B backbone; +17.60 over the 4B self-teacher), outperforming all baselines on both subsets.


\subsection{OVBench}

\label{sec:supp_ovbench}

OVBench~\cite{huang2025ovbench} evaluates online temporal perception and memory across 16 multiple-choice subtasks covering procedural activities, object states and trajectories, and action dynamics.

\begin{table}[!htbp]
\centering
\footnotesize
\setlength{\tabcolsep}{2.8pt}
\renewcommand{\arraystretch}{1.05}
\caption{OVBench results across all 16 subtasks. Overall is the 16-subtask macro-average.}
\label{tab:supp_ovbench}\label{tab:supp_ovbench_b}
\resizebox{\linewidth}{!}{%
\begin{tabular}{lrrrrrrrrrrrrrrrrr}
\toprule
\textbf{Method} & SL & SV & PR & GSP & TR & MP & OT & OP & OES & OPr & AP & AL & AR & AA & AS & AT & \textbf{Overall} \\
\midrule
\multicolumn{18}{l}{\textit{Streaming video MLLMs}} \\
\midrule
ThinkStream-3B & 21.44 & 45.48 & 47.04 & 48.64 & 31.29 & 27.61 & 26.71 & 9.91 & 14.77 & 43.69 & 47.64 & 23.12 & 26.56 & 41.03 & 53.02 & 47.83 & 34.74 \\
AURA-8B & 27.40 & 62.51 & 65.68 & 71.82 & 57.98 & 30.98 & 46.27 & 52.01 & 49.23 & 72.00 & 61.80 & 31.88 & 28.12 & 61.54 & 67.91 & 74.35 & 53.84 \\
VideoChat3-4B & 30.61 & 51.47 & 68.93 & 52.73 & \underline{80.98} & 26.69 & \underline{59.32} & 82.97 & \underline{91.08} & 67.38 & 58.37 & 24.69 & 33.44 & 48.72 & 79.53 & \underline{94.35} & 59.45 \\
JoyAI-8B & 30.17 & 55.57 & 67.02 & 63.94 & 74.54 & 33.74 & 50.00 & \textbf{88.85} & 88.92 & \underline{72.92} & 47.21 & 35.31 & \underline{39.06} & 43.59 & 65.58 & \underline{94.35} & 59.42 \\
StreamOPD-4B & 24.42 & 60.13 & 62.62 & 66.52 & 64.42 & 26.07 & 37.27 & 35.91 & 36.31 & 60.92 & 48.07 & 24.69 & 26.88 & 46.15 & 67.44 & 77.83 & 47.85 \\
StreamForest-7B & 28.62 & 54.23 & 63.29 & 58.94 & \textbf{81.90} & 33.74 & \textbf{60.56} & \underline{87.93} & \textbf{92.62} & \textbf{73.23} & \underline{63.52} & \textbf{47.50} & \textbf{49.38} & 53.85 & 62.79 & \textbf{95.22} & \textbf{62.96} \\
\midrule
\multicolumn{18}{l}{\textit{Offline video MLLMs}} \\
\midrule
Qwen2.5-VL-3B & 28.73 & 48.91 & 66.54 & 58.33 & 60.43 & 30.06 & 46.58 & 29.41 & 25.85 & 65.23 & 59.23 & 25.00 & 25.94 & 38.46 & 61.86 & 46.96 & 44.84 \\
Qwen2.5-VL-7B & 29.50 & 51.09 & 69.50 & 55.61 & 60.12 & 22.39 & 50.00 & 41.80 & 10.46 & 61.23 & 39.91 & 29.69 & 33.12 & 41.03 & 62.33 & 82.17 & 46.25 \\
Qwen3-VL-4B & 27.07 & 56.71 & 65.87 & 58.18 & 64.11 & 22.09 & 53.73 & 52.01 & 45.23 & 71.08 & 48.93 & 29.69 & 28.12 & 33.33 & 72.09 & 69.13 & 49.84 \\
InternVL3.5-8B & 29.06 & 49.48 & 69.02 & 54.39 & 55.83 & 30.98 & 48.76 & 36.22 & 27.08 & 65.85 & 47.21 & 30.00 & 27.19 & 44.87 & 67.91 & 63.48 & 46.71 \\
MiniCPM-V-4.5-8B & 26.63 & 49.38 & 65.20 & 58.18 & 63.50 & \textbf{36.50} & 45.34 & 16.72 & 44.00 & 55.69 & 44.21 & 29.69 & 31.87 & 44.87 & 64.19 & 86.09 & 47.63 \\
\midrule
\multicolumn{18}{l}{\textit{StreamAgent and StreamAPD (Ours)}} \\
\midrule
Qwen3-VL-8B & 28.07 & 58.71 & 66.92 & 66.97 & 72.70 & 24.54 & 54.66 & 48.30 & 51.08 & 68.62 & 45.49 & 30.63 & 32.19 & 50.00 & 77.67 & 84.78 & 53.83 \\
\quad + StreamAgent & \underline{31.49} & 58.80 & 70.46 & 69.70 & 72.70 & 26.99 & 57.45 & 56.66 & 57.23 & 68.92 & 51.50 & 36.56 & 31.56 & 46.15 & 74.42 & 83.91 & 55.91 \\
\rowcolor{apdrow}
\quad + StreamAPD & 30.50 & 61.18 & \underline{70.75} & 72.12 & 68.10 & 28.53 & 56.52 & 52.63 & 56.92 & 70.46 & 57.08 & 42.81 & 31.56 & 61.54 & 80.47 & 80.00 & 57.57 \\
\addlinespace[2.5pt]
Qwen3.5-9B & 24.09 & 56.71 & 66.73 & 61.82 & 59.20 & 29.45 & 34.47 & 35.29 & 42.15 & 60.62 & 58.80 & 25.62 & 30.31 & 38.46 & 60.47 & 63.04 & 46.70 \\
\quad + StreamAgent & 29.72 & \underline{62.89} & 69.89 & 70.45 & 69.94 & 26.38 & 47.83 & 57.59 & 54.15 & 62.46 & 58.37 & 36.56 & 38.44 & 55.13 & \underline{85.12} & 80.43 & 56.58 \\
\rowcolor{apdrow}
\quad + StreamAPD & \textbf{32.15} & \textbf{63.27} & \textbf{74.09} & \textbf{73.64} & 69.94 & 26.99 & 51.24 & 51.39 & 78.15 & 70.46 & 60.94 & \underline{43.75} & 32.19 & \underline{62.82} & \textbf{86.05} & 85.65 & \underline{60.17} \\
\addlinespace[2.5pt]
Qwen3.5-4B & 23.09 & 57.56 & 63.19 & 62.73 & 56.44 & 30.98 & 34.47 & 35.60 & 27.08 & 56.92 & 58.37 & 24.38 & 23.12 & 41.03 & 53.02 & 47.39 & 43.46 \\
\quad + StreamAgent & 24.75 & 58.80 & 63.77 & 67.27 & 57.06 & \underline{34.05} & 37.27 & 51.39 & 37.23 & 59.08 & 54.94 & 24.06 & 28.12 & 46.15 & 70.70 & 65.22 & 48.74 \\
\rowcolor{apdrow}
\quad + StreamAPD & \underline{31.49} & 60.61 & 65.49 & 72.12 & 67.18 & 32.82 & 46.89 & 54.18 & 60.31 & 64.62 & 50.64 & 35.94 & 28.12 & \textbf{64.10} & 83.26 & 80.00 & 56.11 \\
\rowcolor{apdrow}
\quad + StreamAPD (T=9B) & 27.62 & 61.94 & 68.36 & \underline{72.88} & 64.42 & 28.22 & 43.48 & 49.85 & 54.15 & \underline{72.92} & \textbf{66.52} & 34.38 & 32.19 & 61.54 & 82.79 & 84.35 & 56.60 \\
\bottomrule
\end{tabular}%
}
\end{table}

\paragraph{Evaluation protocol.}
Each question is evaluated under the official multiple-choice scoring protocol, and Overall is the macro-average across all 16 subtasks.

\paragraph{Results.}
StreamAPD improves Overall accuracy by +3.74 on Qwen3-VL-8B, +13.47 on Qwen3.5-9B, and +12.65 on Qwen3.5-4B (+13.14 with the 9B teacher). Gains are largest on state-tracking and temporal-ordering subtasks such as Object Existence State (OES, +36.00 on Qwen3.5-9B) and Action Sequence (AS, +25.58, reaching \textbf{86.05}), with our models also achieving the highest scores on Step Localization (SL, \textbf{32.15}), Step Verification (SV, \textbf{63.27}), Procedure Recall (PR, \textbf{74.09}), Goal/Step Prediction (GSP, \textbf{73.64}), Action Anticipation (AA, \textbf{64.10}), and Action Persistence (AP, \textbf{66.52}).


\subsection{ODVBench}

\label{sec:supp_odvbench}

ODVBench~\cite{zeng2025streamforestefficientonlinevideo} evaluates online driving scene understanding across 12 multiple-choice subtasks covering traffic perception, memory, decision-making, and risk analysis.

\begin{table}[!htbp]
\centering
\footnotesize
\setlength{\tabcolsep}{5.5pt}
\renewcommand{\arraystretch}{1.05}
\caption{ODVBench results across 12 driving subtasks. Overall is question-level accuracy across all subtasks.}
\label{tab:supp_odvbench}
\begin{tabular}{lrrrrrrrrrrrrr}
\toprule
\textbf{Method} & RTP & PTM & DDM & HD & TCD & KIE & AP & LP & DP & RP & RA & ARA & \textbf{Overall} \\
\midrule
\multicolumn{14}{l}{\textit{Streaming video MLLMs}} \\
\midrule
ThinkStream-3B & 45.57 & 53.83 & 30.36 & 20.33 & 61.82 & 49.06 & 47.12 & 74.05 & 46.17 & 49.19 & 43.84 & 38.46 & 49.43 \\
AURA-8B & 70.24 & 67.25 & 45.87 & \underline{69.11} & 38.18 & 67.92 & 52.16 & 66.22 & 46.64 & \textbf{65.45} & 80.64 & 59.62 & 60.52 \\
VideoChat3-4B & 65.16 & \textbf{83.10} & 31.68 & \textbf{90.24} & 65.45 & 69.81 & \textbf{75.79} & \textbf{90.58} & \textbf{56.72} & \underline{61.68} & \textbf{92.80} & 63.46 & \textbf{70.34} \\
JoyAI-8B & 70.06 & \underline{78.22} & 45.87 & 47.97 & 72.73 & \textbf{90.57} & \underline{75.50} & 86.90 & \underline{52.22} & 39.18 & \underline{88.00} & 50.64 & \underline{64.76} \\
StreamOPD-4B & 50.85 & 54.18 & 42.57 & 35.77 & 58.18 & 47.17 & 52.45 & 77.60 & 47.45 & 44.13 & 60.16 & 45.51 & 53.12 \\
StreamForest-7B & 52.17 & 64.81 & 37.62 & 16.26 & 60.00 & 54.72 & 73.78 & 83.35 & 45.97 & 60.39 & 72.96 & 46.79 & 60.05 \\
\midrule
\multicolumn{14}{l}{\textit{Offline video MLLMs}} \\
\midrule
Qwen2.5-VL-3B & 47.27 & 50.35 & 33.00 & 2.44 & 50.91 & 50.94 & 61.38 & 82.25 & 47.24 & 29.60 & 60.80 & 40.38 & 50.68 \\
Qwen2.5-VL-7B & 52.54 & 59.23 & 33.00 & 17.89 & 58.18 & 67.92 & 53.17 & 81.88 & 46.10 & 54.68 & 75.04 & 53.85 & 56.62 \\
Qwen3-VL-4B & 64.41 & 66.03 & 36.96 & 4.07 & 0.00 & 56.60 & 60.95 & 81.15 & 48.86 & 51.99 & 73.28 & 46.79 & 58.21 \\
InternVL3.5-8B & 53.86 & 57.49 & 40.26 & 14.63 & 56.36 & 39.62 & 43.66 & 70.50 & 45.77 & 40.69 & 71.84 & 51.28 & 51.59 \\
MiniCPM-V-4.5-8B & 51.04 & 51.22 & 43.89 & 24.39 & \underline{74.55} & 47.17 & 56.48 & 81.52 & 47.24 & 41.01 & 61.92 & 42.95 & 53.40 \\
\midrule
\multicolumn{14}{l}{\textit{StreamAgent and StreamAPD (Ours)}} \\
\midrule
Qwen3-VL-8B & 67.42 & 66.38 & 46.86 & 14.63 & 49.09 & 64.15 & 49.86 & 81.03 & 47.92 & 48.98 & 76.80 & 51.28 & 58.22 \\
\quad + StreamAgent & 76.27 & 67.25 & 49.83 & 48.78 & 65.45 & 79.25 & 64.27 & 82.74 & 48.79 & 56.84 & 80.80 & 61.54 & 63.91 \\
\rowcolor{apdrow}
\quad + StreamAPD & \underline{79.85} & 70.38 & 53.47 & 40.65 & 56.36 & 62.26 & 61.82 & 81.52 & 47.51 & 56.94 & 80.96 & 55.77 & 63.45 \\
\addlinespace[2.5pt]
Qwen3.5-9B & 60.08 & 65.16 & 45.87 & 44.72 & 61.82 & 69.81 & 43.80 & 79.44 & 50.47 & 38.64 & 75.04 & 62.82 & 56.52 \\
\quad + StreamAgent & 75.71 & 72.82 & 55.12 & 43.09 & \textbf{87.27} & 75.47 & 54.03 & 83.72 & 49.60 & 50.48 & 78.72 & \underline{64.10} & 62.79 \\
\rowcolor{apdrow}
\quad + StreamAPD & \textbf{83.05} & 74.56 & \textbf{62.71} & 30.08 & 43.64 & \underline{83.02} & 47.84 & \underline{88.86} & 50.67 & 48.33 & 81.12 & \textbf{68.59} & 63.63 \\
\addlinespace[2.5pt]
Qwen3.5-4B & 51.79 & 53.48 & 38.94 & 51.22 & 52.73 & 47.17 & 54.18 & 78.70 & 46.57 & 52.64 & 58.40 & 42.95 & 54.35 \\
\quad + StreamAgent & 60.26 & 64.63 & 56.44 & 43.90 & 52.73 & 35.85 & 49.42 & 57.16 & 46.98 & 56.62 & 64.80 & 58.97 & 55.07 \\
\rowcolor{apdrow}
\quad + StreamAPD & 77.40 & 77.00 & 58.09 & 39.02 & 58.18 & 60.38 & 62.97 & 80.78 & 46.98 & 60.28 & 74.40 & 55.77 & 63.78 \\
\rowcolor{apdrow}
\quad + StreamAPD (T=9B) & 75.33 & 73.52 & \underline{59.08} & 22.76 & 72.73 & 50.94 & 60.95 & 83.23 & 48.52 & 49.09 & 74.56 & 53.21 & 61.85 \\
\bottomrule
\end{tabular}
\end{table}

\paragraph{Evaluation protocol.}
Following the official Qwen evaluation adapter in ODVBench, offline backbones, StreamAgent, and StreamAPD sample frames at 2 FPS over each annotated interval. Overall reports question-level accuracy across all subtasks.

\paragraph{Results.}
StreamAPD improves Overall accuracy by +5.23 on Qwen3-VL-8B, +7.11 on Qwen3.5-9B, and +9.43 on Qwen3.5-4B. On Qwen3.5-9B, it reaches the highest scores on Real-time Traffic Perception (RTP, \textbf{83.05}, +22.97), Driving Decision-Making (DDM, \textbf{62.71}, +16.84), and Accident Reason Answering (ARA, \textbf{68.59}, +5.77), and gains +9.40 on Past Traffic Memory (PTM).


\subsection{PhoStream}

\label{sec:supp_phostream}

PhoStream~\cite{lu2026phostream} evaluates multi-turn streaming interaction across three query categories: Backward (past events), Instant (present scene), and Forward (proactive queries whose target visual conditions occur after the query timestamp).

\begin{table}[!htbp]
\centering
\footnotesize
\setlength{\tabcolsep}{29.5pt}
\renewcommand{\arraystretch}{1.05}
\caption{PhoStream results by question category. Overall is the question-weighted average across all queries.}
\label{tab:supp_phostream}\label{tab:supp_phostream_omnimmi}
\begin{tabular}{lrrrr}
\toprule
\textbf{Method} & Backward & Instant & Forward & \textbf{Overall} \\
\midrule
\multicolumn{5}{l}{\textit{Streaming video MLLMs}} \\
\midrule
ThinkStream-3B & 28.19 & 31.86 & 1.14 & 15.67 \\
AURA-8B & 57.28 & 67.08 & \textbf{51.03} & \textbf{57.04} \\
VideoChat3-4B & 1.73 & 3.24 & 23.85 & 13.30 \\
JoyAI-8B & 56.21 & 64.53 & 5.40 & 33.12 \\
StreamOPD-4B & 57.81 & 69.08 & 0.01 & 32.08 \\
StreamForest-7B & 40.46 & 50.07 & 0.17 & 23.04 \\
\midrule
\multicolumn{5}{l}{\textit{Offline video MLLMs}} \\
\midrule
Qwen2.5-VL-3B & 49.65 & 59.56 & 0.01 & 27.62 \\
Qwen2.5-VL-7B & 52.80 & 63.27 & 0.29 & 29.49 \\
Qwen3-VL-4B & 60.53 & 67.66 & 13.36 & 38.92 \\
InternVL3.5-8B & 34.46 & 42.32 & 0.54 & 19.73 \\
MiniCPM-V-4.5-8B & 53.20 & 60.77 & 0.25 & 28.81 \\
\midrule
\multicolumn{5}{l}{\textit{StreamAgent and StreamAPD (Ours)}} \\
\midrule
Qwen3-VL-8B & \underline{62.35} & 70.05 & 5.55 & 36.07 \\
\quad + StreamAgent & 61.05 & 71.12 & 36.16 & 51.51 \\
\rowcolor{apdrow}
\quad + StreamAPD & 62.30 & 71.26 & \underline{41.08} & \underline{54.27} \\
\addlinespace[2.5pt]
Qwen3.5-9B & \textbf{63.21} & \textbf{71.55} & 5.74 & 36.77 \\
\quad + StreamAgent & 59.22 & 69.78 & 29.88 & 47.58 \\
\rowcolor{apdrow}
\quad + StreamAPD & 61.18 & \underline{71.31} & 17.09 & 42.00 \\
\addlinespace[2.5pt]
Qwen3.5-4B & 59.18 & 67.87 & 0.58 & 32.28 \\
\quad + StreamAgent & 60.23 & 70.08 & 29.62 & 47.75 \\
\rowcolor{apdrow}
\quad + StreamAPD & 59.29 & 71.00 & 31.77 & 48.91 \\
\rowcolor{apdrow}
\quad + StreamAPD (T=9B) & 58.84 & 69.01 & 24.63 & 44.64 \\
\bottomrule
\end{tabular}
\end{table}

\paragraph{Evaluation protocol.}
Following the official scoring protocol, models run on the 1 Hz timeline with visual inputs and maintain their own generated dialogue history; Instant and Backward queries are scored at the query timestamp, and Forward queries are scored within $[t_{\text{target}}, t_{\text{target}} + 2\text{s}]$. Open-ended scores (0--5) are rescaled to 0--100, and Overall is the question-weighted average.

\paragraph{Results.}
Offline baselines score poorly on Forward queries (0.01 to 13.36; 0.58 to 5.74 on the three base models). StreamAgent and StreamAPD improve Forward scores by +30.61 and +35.53 on Qwen3-VL-8B (reaching \underline{41.08} Forward and \underline{54.27} Overall), +24.14 and +11.35 on Qwen3.5-9B, and +29.04 and +31.19 on Qwen3.5-4B (+16.63 Overall).

\subsection{OmniMMI}

\label{sec:supp_omnimmi}

OmniMMI~\cite{wang2025omnimmi} evaluates interactive multimodal understanding in streaming video contexts. We evaluate all five visual subtasks: Action Prediction (AP), Speaker Identification (SI), Multi-turn Dependency (MD), State Grounding (SG), and Proactive Alerting (PA), excluding the audio-only Proactive Turn-Taking subtask.

\begin{table}[!htbp]
\centering
\footnotesize
\setlength{\tabcolsep}{20.5pt}
\renewcommand{\arraystretch}{1.05}
\caption{OmniMMI results across five visual subtasks. Overall is the five-task macro-average.}
\label{tab:supp_omnimmi}
\begin{tabular}{lrrrrrr}
\toprule
\textbf{Method} & AP & SI & MD & SG & PA & \textbf{Overall} \\
\midrule
\multicolumn{7}{l}{\textit{Streaming video MLLMs}} \\
\midrule
ThinkStream-3B & 4.00 & 10.00 & 0.67 & 4.00 & 4.50 & 4.63 \\
AURA-8B & 26.00 & 21.00 & 4.33 & 15.00 & 43.50 & 21.97 \\
VideoChat3-4B & 22.50 & 16.00 & 3.33 & 16.00 & 15.50 & 14.67 \\
JoyAI-8B & 21.00 & \underline{29.00} & 5.00 & \underline{16.33} & 17.50 & 17.77 \\
StreamOPD-4B & 27.50 & 23.50 & 5.00 & 6.67 & 0.00 & 12.53 \\
StreamForest-7B & \underline{35.50} & 19.00 & 3.00 & 2.67 & 0.00 & 12.03 \\
\midrule
\multicolumn{7}{l}{\textit{Offline video MLLMs}} \\
\midrule
Qwen2.5-VL-3B & 24.50 & 16.00 & 4.67 & 2.67 & 5.50 & 10.67 \\
Qwen2.5-VL-7B & 30.50 & 19.50 & 2.33 & 6.67 & 3.00 & 12.40 \\
Qwen3-VL-4B & 33.00 & 23.50 & 2.33 & 7.00 & 42.00 & 21.57 \\
InternVL3.5-8B & 25.00 & 24.00 & 2.33 & 5.67 & 25.50 & 16.50 \\
MiniCPM-V-4.5-8B & 28.00 & 20.50 & 3.67 & 5.33 & 8.00 & 13.10 \\
\midrule
\multicolumn{7}{l}{\textit{StreamAgent and StreamAPD (Ours)}} \\
\midrule
Qwen3-VL-8B & 34.50 & \textbf{30.50} & 5.00 & 5.33 & 38.50 & 22.77 \\
\quad + StreamAgent & 30.00 & 20.50 & 4.33 & 10.00 & \underline{53.00} & 23.57 \\
\rowcolor{apdrow}
\quad + StreamAPD & 31.00 & \underline{29.00} & \textbf{8.00} & \textbf{19.00} & 32.00 & 23.80 \\
\addlinespace[2.5pt]
Qwen3.5-9B & 33.00 & \underline{29.00} & 5.33 & 6.67 & 0.00 & 14.80 \\
\quad + StreamAgent & 34.50 & \underline{29.00} & 5.33 & 9.67 & \textbf{60.50} & \textbf{27.80} \\
\rowcolor{apdrow}
\quad + StreamAPD & \textbf{36.50} & 25.00 & \underline{6.00} & 13.67 & 48.50 & \underline{25.93} \\
\addlinespace[2.5pt]
Qwen3.5-4B & 30.00 & 24.50 & 5.67 & 4.67 & 13.00 & 15.57 \\
\quad + StreamAgent & 29.50 & 21.50 & 4.67 & 6.67 & 51.50 & 22.77 \\
\rowcolor{apdrow}
\quad + StreamAPD & 28.00 & 19.00 & 5.00 & 15.33 & 31.50 & 19.77 \\
\rowcolor{apdrow}
\quad + StreamAPD (T=9B) & 33.50 & 19.00 & 5.67 & \underline{16.33} & 30.00 & 20.90 \\
\bottomrule
\end{tabular}
\end{table}

\paragraph{Evaluation protocol.}
Following the official scoring rules for AP, SI, MD, and SG, each model's previous outputs are fed into dependent turns; AP and SI report question accuracy, while MD and SG require all turns in a session to be correct. For PA, we adopt the interval-matching scoring rule of OneStreamer~\cite{zeng2026onestreamer}, polling models at 1 Hz and scoring whether the first alert falls within the ground-truth interval. Overall is the five-task macro-average.

\paragraph{Results.}
Both methods improve Overall accuracy across all three backbones, with Qwen3.5-9B gaining +13.00 (StreamAgent, reaching \textbf{27.80}) and +11.13 (StreamAPD). StreamAgent achieves the best single-turn PA score (\textbf{60.50}, +60.50 on Qwen3.5-9B; +14.50 on Qwen3-VL-8B and +38.50 on Qwen3.5-4B), while StreamAPD achieves the best scores on AP (\textbf{36.50}), MD (\textbf{8.00}), and multi-turn SG (\textbf{19.00}, +13.67 on Qwen3-VL-8B; +7.00 on Qwen3.5-9B and +11.66 on Qwen3.5-4B with the 9B teacher) while also boosting PA by +48.50 on Qwen3.5-9B and +18.50 on Qwen3.5-4B.


\subsection{ViSpeak}

\label{sec:supp_vispeak}

ViSpeak~\cite{fu2025vispeak} evaluates visual instruction feedback in streaming videos. Following OneStreamer~\cite{zeng2026onestreamer}, we select its six streaming subtasks: Anomaly Warning (AW), Gesture Understanding (GU), Humor Reaction (HR), Visual Interruption (VI), Visual Termination (VT), and Visual Wake-Up (VW).

\begin{table}[!htbp]
\centering
\footnotesize
\setlength{\tabcolsep}{16.5pt}
\renewcommand{\arraystretch}{1.05}
\caption{ViSpeak timing-gated content scores (0--5 scale). Overall is the macro-average across the six subtasks.}
\label{tab:supp_vispeak}\label{tab:supp_vispeak_spot}
\begin{tabular}{lrrrrrrr}
\toprule
\textbf{Method} & AW & GU & HR & VI & VT & VW & \textbf{Overall} \\
\midrule
\multicolumn{8}{l}{\textit{Streaming video MLLMs}} \\
\midrule
ThinkStream-3B & 0.04 & 0.23 & 0.09 & 0.05 & 0.06 & 0.01 & 0.08 \\
AURA-8B & 0.84 & 0.17 & 0.03 & 0.65 & 3.56 & 0.00 & 0.87 \\
VideoChat3-4B & 0.04 & 0.30 & 0.00 & 1.65 & 1.85 & 3.80 & 1.27 \\
JoyAI-8B & 0.07 & 0.17 & 0.46 & 0.40 & 3.65 & 3.32 & 1.34 \\
StreamOPD-4B & 0.81 & 0.84 & 0.00 & 0.24 & \underline{4.40} & 4.75 & 1.84 \\
StreamForest-7B & 0.49 & 0.71 & 0.68 & 0.61 & 3.15 & 4.71 & 1.73 \\
\midrule
\multicolumn{8}{l}{\textit{Offline video MLLMs}} \\
\midrule
Qwen2.5-VL-3B & 0.19 & 0.98 & 0.54 & 1.91 & \underline{4.40} & \textbf{4.95} & 2.16 \\
Qwen2.5-VL-7B & 0.61 & 0.95 & 0.64 & 3.79 & 3.76 & 4.80 & 2.43 \\
Qwen3-VL-4B & 1.00 & 1.61 & 1.05 & 3.73 & 4.00 & \underline{4.90} & \textbf{2.72} \\
InternVL3.5-8B & 0.97 & 1.17 & 0.49 & \textbf{3.96} & 3.80 & \textbf{4.95} & 2.56 \\
MiniCPM-V-4.5-8B & 0.51 & 1.47 & 0.47 & 3.64 & 3.86 & \textbf{4.95} & 2.48 \\
\midrule
\multicolumn{8}{l}{\textit{StreamAgent and StreamAPD (Ours)}} \\
\midrule
Qwen3-VL-8B & \textbf{1.40} & 1.58 & 0.69 & 0.35 & 4.10 & 4.70 & 2.14 \\
\quad + StreamAgent & 0.24 & 1.58 & 0.82 & \underline{3.95} & 4.20 & \textbf{4.95} & \underline{2.62} \\
\rowcolor{apdrow}
\quad + StreamAPD & \underline{1.21} & 1.39 & 0.94 & 1.85 & 4.30 & \textbf{4.95} & 2.44 \\
\addlinespace[2.5pt]
Qwen3.5-9B & 1.16 & 1.08 & 0.93 & 0.15 & 1.30 & 0.30 & 0.82 \\
\quad + StreamAgent & 0.33 & \textbf{1.96} & 0.90 & 1.25 & \textbf{4.45} & \textbf{4.95} & 2.31 \\
\rowcolor{apdrow}
\quad + StreamAPD & 0.72 & 1.33 & \underline{1.12} & 0.00 & 4.30 & 4.51 & 2.00 \\
\addlinespace[2.5pt]
Qwen3.5-4B & 0.81 & 1.61 & 0.00 & 1.28 & 4.31 & 4.70 & 2.12 \\
\quad + StreamAgent & 0.41 & 1.17 & 0.97 & 0.25 & 2.90 & 4.25 & 1.66 \\
\rowcolor{apdrow}
\quad + StreamAPD & 0.63 & \underline{1.67} & \textbf{1.31} & 0.00 & 4.25 & \textbf{4.95} & 2.13 \\
\rowcolor{apdrow}
\quad + StreamAPD (T=9B) & 0.70 & 1.25 & 1.01 & 0.00 & 4.20 & \textbf{4.95} & 2.02 \\
\bottomrule
\end{tabular}
\end{table}

\paragraph{Evaluation protocol.}
We adopt the timing-gated scoring rule of OneStreamer~\cite{zeng2026onestreamer}: models observe the stream at 1 FPS and evaluation scores the first response. A response within the valid time window (up to $2\text{s}$ after the annotated timestamp or interval) is graded from 0 to 5 under the official rubric, and responses outside the window receive 0. Overall is the six-subtask macro-average (rescaled to 0--100 for the Overall mean in Table~\ref{tab:main_results}).

\paragraph{Results.}
StreamAPD outperforms all online baselines (0.08 to 1.84) across all three backbones, and both StreamAgent and StreamAPD improve Overall scores on Qwen3-VL-8B (+0.48 and +0.30) and Qwen3.5-9B (+1.49 and +1.18, with StreamAPD gaining +3.00 on VT and +4.21 on VW), reaching the highest scores on GU (\textbf{1.96}), HR (\textbf{1.31}), VT (\textbf{4.45}), and VW (\textbf{4.95}). We also note that offline baselines achieve competitive scores on ViSpeak, partly because the first evaluation timestamp already falls within the valid window on all GU clips and most VW clips, allowing immediate responses at the first step to satisfy the timing criterion.


\subsection{SPOT-Bench}

\label{sec:supp_spot}

SPOT-Bench~\cite{chatterjee2026spot} evaluates continuous proactive interaction across six subtasks: Action Boundary Detection (ABD) and Point-of-no-return Detection (PNR) for event detection, Streaming Question Answering (SQA) and Streaming Procedural Guidance (SPG) for proactive interaction, and Solicited Intervention (SI) and Unsolicited Intervention (UI) for error intervention.

\begin{table}[!htbp]
\centering
\footnotesize
\setlength{\tabcolsep}{16.5pt}
\renewcommand{\arraystretch}{1.05}
\caption{SPOT-Bench Timeliness-F1@5 results across six subtasks. Overall is the six-task macro-average.}
\label{tab:supp_spot}
\begin{tabular}{lrrrrrrr}
\toprule
\textbf{Method} & ABD & PNR & SQA & SPG & SI & UI & \textbf{Overall} \\
\midrule
\multicolumn{8}{l}{\textit{Streaming video MLLMs}} \\
\midrule
ThinkStream-3B & 5.57 & 3.53 & 0.16 & 1.68 & 0.02 & 0.63 & 1.93 \\
AURA-8B & 25.69 & 4.83 & 6.71 & 6.94 & 0.00 & 0.00 & 7.36 \\
VideoChat3-4B & 18.99 & 11.01 & 5.11 & 1.66 & 0.00 & 0.00 & 6.13 \\
JoyAI-8B & 8.07 & 12.00 & 4.28 & 21.98 & 0.00 & \textbf{7.94} & 9.05 \\
StreamOPD-4B & 5.88 & 11.74 & 3.20 & 0.00 & 0.00 & 0.00 & 3.47 \\
StreamForest-7B & 1.52 & 1.86 & 1.42 & 0.14 & 0.00 & 0.00 & 0.82 \\
\midrule
\multicolumn{8}{l}{\textit{Offline video MLLMs}} \\
\midrule
Qwen2.5-VL-3B & 5.93 & 6.55 & 2.36 & 0.87 & 0.11 & 0.00 & 2.64 \\
Qwen2.5-VL-7B & 9.85 & 9.73 & 4.18 & 0.00 & 0.00 & 0.00 & 3.96 \\
Qwen3-VL-4B & 10.61 & 9.12 & 8.38 & 2.12 & 0.00 & 5.37 & 5.93 \\
InternVL3.5-8B & 10.35 & 8.72 & 7.92 & 1.26 & 0.00 & 4.83 & 5.51 \\
MiniCPM-V-4.5-8B & 7.39 & 11.59 & 9.42 & 3.93 & 0.00 & 6.14 & 6.41 \\
\midrule
\multicolumn{8}{l}{\textit{StreamAgent and StreamAPD (Ours)}} \\
\midrule
Qwen3-VL-8B & 8.24 & 7.95 & 3.17 & 1.51 & 0.00 & 0.00 & 3.48 \\
\quad + StreamAgent & 35.50 & \underline{30.25} & 16.03 & 8.93 & \underline{1.48} & \underline{6.60} & 16.46 \\
\rowcolor{apdrow}
\quad + StreamAPD & 38.64 & 24.61 & 17.03 & \underline{22.75} & \textbf{3.31} & 1.67 & \underline{18.00} \\
\addlinespace[2.5pt]
Qwen3.5-9B & 8.29 & 7.15 & 3.40 & 3.69 & 0.00 & 0.00 & 3.76 \\
\quad + StreamAgent & \textbf{44.11} & 27.88 & \textbf{18.70} & 21.26 & 0.00 & 1.82 & \textbf{18.96} \\
\rowcolor{apdrow}
\quad + StreamAPD & 33.82 & 10.74 & \underline{17.13} & \textbf{27.24} & 0.00 & 2.55 & 15.24 \\
\addlinespace[2.5pt]
Qwen3.5-4B & 6.63 & 13.56 & 1.57 & 0.00 & 0.00 & 5.41 & 4.53 \\
\quad + StreamAgent & 29.88 & \textbf{30.75} & 7.72 & 18.53 & 0.00 & 0.00 & 14.48 \\
\rowcolor{apdrow}
\quad + StreamAPD & 25.38 & 13.03 & 7.50 & 17.78 & 0.00 & 3.04 & 11.12 \\
\rowcolor{apdrow}
\quad + StreamAPD (T=9B) & \underline{41.69} & 29.47 & 9.48 & 16.10 & 0.92 & 4.99 & 17.11 \\
\bottomrule
\end{tabular}
\end{table}

\paragraph{Evaluation protocol.}
Following the official scoring protocol, models are polled at 1 Hz and evaluated with the official Timeliness-F1@5 metric, which matches up to five predictions per event slot and penalizes unmatched or redundant outputs as false positives. Overall is the six-subtask macro-average.

\paragraph{Results.}
Offline baselines score only 2.64 to 6.41 Overall (3.48 to 4.53 on the three base models) due to false-positive penalties from speaking at every step. StreamAgent and StreamAPD improve Overall scores by +12.98 and +14.52 on Qwen3-VL-8B, +15.20 (reaching \textbf{18.96}) and +11.48 on Qwen3.5-9B, and +9.95 and +6.59 on Qwen3.5-4B (+12.58 with the 9B teacher), outperforming all online baselines (0.82 to 9.05). On multi-step SPG, StreamAPD also improves over StreamAgent by +13.82 on Qwen3-VL-8B and +5.98 on Qwen3.5-9B (reaching \textbf{27.24}).


\subsection{IPIBench}

\label{sec:supp_ipi}

IPIBench~\cite{li2026ipibench} evaluates interactive proactive intelligence across multi-turn sessions in nine subtasks across three dimensions: Proactive Monitoring (Proactive Timing, PT; Proactive Understanding, PU; Repeated Proactiveness, RP), Interleaved Reactive--Proactive Interaction (Reactive to Proactive, R2P; Reactive after Proactive, RaP; Reactive under Proactive, RuP), and Proactive Task Management (Multi-task Management, MTM; Task Cancellation, TC; Task Modification, TM).

\begin{table}[!htbp]
\centering
\footnotesize
\setlength{\tabcolsep}{5.6pt}
\renewcommand{\arraystretch}{1.05}
\caption{IPIBench subtask, dimension, and overall results.}
\label{tab:supp_ipi}
\begin{tabular}{lrrrrrrrrrrrrr}
\toprule
 & \multicolumn{3}{c}{\textbf{Monitoring}} & \multicolumn{3}{c}{\textbf{Interleaved}} & \multicolumn{3}{c}{\textbf{Management}} & \multicolumn{4}{c}{\textbf{Summary}} \\
\cmidrule(lr){2-4}\cmidrule(lr){5-7}\cmidrule(lr){8-10}\cmidrule(lr){11-14}
\textbf{Method} & PT & PU & RP & R2P & RaP & RuP & MTM & TC & TM & Mon. & Int. & Mgt. & \textbf{Overall} \\
\midrule
\multicolumn{14}{l}{\textit{Streaming video MLLMs}} \\
\midrule
ThinkStream-3B & 5.70 & 1.31 & 0.94 & 0.00 & 0.78 & 1.10 & 1.89 & 0.46 & 0.34 & 2.65 & 0.63 & 0.90 & 1.39 \\
AURA-8B & 10.14 & 0.41 & 0.47 & 10.75 & 2.59 & 4.83 & 0.00 & 0.00 & 1.34 & 3.67 & 6.06 & 0.45 & 3.39 \\
VideoChat3-4B & 27.35 & 16.91 & 10.85 & 2.93 & 1.55 & 0.55 & 6.62 & \underline{29.17} & 19.13 & 18.37 & 1.68 & 18.31 & 12.78 \\
JoyAI-8B & 32.37 & 7.98 & 1.89 & 14.98 & 14.51 & 3.45 & 0.47 & \textbf{47.22} & 7.72 & 14.08 & 10.98 & 18.47 & 14.51 \\
StreamOPD-4B & 13.35 & 2.72 & 1.42 & 25.08 & 5.18 & 7.18 & 2.60 & 1.85 & 12.08 & 5.83 & 12.48 & 5.51 & 7.94 \\
StreamForest-7B & 2.27 & 0.57 & 0.00 & 8.79 & 0.00 & 0.00 & 0.00 & 2.78 & 0.00 & 0.95 & 2.93 & 0.93 & 1.60 \\
\midrule
\multicolumn{14}{l}{\textit{Offline video MLLMs}} \\
\midrule
Qwen2.5-VL-3B & 1.97 & 2.01 & 0.00 & 3.91 & 0.78 & 0.69 & 0.00 & 0.93 & 0.00 & 1.33 & 1.79 & 0.31 & 1.14 \\
Qwen2.5-VL-7B & 30.22 & 4.99 & 16.51 & 5.86 & 6.48 & 4.70 & 4.73 & 1.85 & 19.13 & 17.24 & 5.68 & 8.57 & 10.50 \\
Qwen3-VL-4B & 50.92 & 27.43 & 8.96 & 31.92 & 27.72 & \textbf{27.35} & 13.95 & 4.63 & 27.85 & 29.10 & 29.00 & 15.48 & 24.53 \\
InternVL3.5-8B & 1.58 & 0.22 & 0.47 & 0.33 & 0.00 & 0.00 & 0.00 & 3.70 & 0.00 & 0.76 & 0.11 & 1.23 & 0.70 \\
MiniCPM-V-4.5-8B & 23.89 & 6.47 & 0.47 & 6.84 & 6.48 & 3.04 & 0.71 & 1.85 & 3.69 & 10.28 & 5.45 & 2.08 & 5.94 \\
\midrule
\multicolumn{14}{l}{\textit{StreamAgent and StreamAPD (Ours)}} \\
\midrule
Qwen3-VL-8B & 47.38 & 29.70 & 6.13 & 29.64 & 22.54 & 20.86 & 10.40 & 1.85 & 18.46 & 27.74 & 24.35 & 10.24 & 20.77 \\
\quad + StreamAgent & 50.58 & 33.73 & 16.98 & 22.80 & 26.42 & 4.14 & 13.48 & 17.59 & 7.38 & 33.76 & 17.79 & 12.82 & 21.46 \\
\rowcolor{apdrow}
\quad + StreamAPD & \underline{56.67} & 31.88 & \textbf{31.13} & \textbf{33.88} & \underline{30.31} & \underline{22.93} & 21.28 & 7.87 & 30.87 & \underline{39.89} & \underline{29.04} & 20.01 & 29.65 \\
\addlinespace[2.5pt]
Qwen3.5-9B & 8.09 & 6.43 & 0.94 & 30.62 & 5.96 & 12.71 & 4.02 & 1.85 & 9.40 & 5.15 & 16.43 & 5.09 & 8.89 \\
\quad + StreamAgent & 42.00 & 21.32 & 1.42 & 26.71 & 27.46 & 3.04 & 1.89 & 16.67 & 19.80 & 21.58 & 19.07 & 12.79 & 17.81 \\
\rowcolor{apdrow}
\quad + StreamAPD & 56.58 & \underline{36.81} & 21.70 & 30.94 & 29.27 & 22.10 & \underline{24.82} & 25.00 & \underline{32.55} & 38.36 & 27.44 & \textbf{27.46} & \textbf{31.09} \\
\addlinespace[2.5pt]
Qwen3.5-4B & 33.35 & 14.69 & 1.89 & 24.76 & 17.10 & 10.64 & 4.73 & 5.56 & 16.78 & 16.64 & 17.50 & 9.02 & 14.39 \\
\quad + StreamAgent & 41.24 & 20.00 & 13.21 & 24.76 & 12.95 & 7.18 & 10.17 & 25.93 & 17.45 & 24.82 & 14.96 & 17.85 & 19.21 \\
\rowcolor{apdrow}
\quad + StreamAPD & 54.25 & 25.80 & 26.89 & 31.60 & \textbf{33.94} & 21.82 & 24.59 & 16.67 & 30.87 & 35.65 & \textbf{29.12} & 24.04 & 29.60 \\
\rowcolor{apdrow}
\quad + StreamAPD (T=9B) & \textbf{57.38} & \textbf{37.21} & \underline{27.83} & \underline{33.55} & 29.27 & 19.75 & \textbf{25.30} & 14.81 & \textbf{33.56} & \textbf{40.81} & 27.53 & \underline{24.56} & \underline{30.96} \\
\bottomrule
\end{tabular}
\end{table}

\paragraph{Evaluation protocol.}
Following the official scoring protocol, models observe the stream at 1 Hz and maintain their own generated dialogue history across turns. Each dimension score averages its three subtasks, and Overall is the macro-average across all nine subtasks.

\paragraph{Results.}
StreamAPD improves Overall accuracy by +8.88 on Qwen3-VL-8B, +22.20 on Qwen3.5-9B (reaching \textbf{31.09}), and +15.21 on Qwen3.5-4B (+16.57 with the 9B teacher), outperforming StreamAgent and all online baselines (1.39 to 14.51) across all three dimensions, with clear gains over StreamAgent on Repeated Proactiveness (RP, +14.15 to \textbf{31.13} on Qwen3-VL-8B; +20.28 on Qwen3.5-9B) and Multi-task Management (MTM, +22.93 on Qwen3.5-9B; \textbf{25.30} on Qwen3.5-4B with the 9B teacher).

\clearpage

\section{Prompts of StreamAgent}
\label{sec:supp_streamagent}

Figures~\ref{fig:supp_prompts_1}--\ref{fig:supp_prompts_3} present the prompt templates used by the six modules of StreamAgent.

\begin{figure}[!htbp]
  \centering
  \setlength{\abovecaptionskip}{3pt}
  \setlength{\belowcaptionskip}{5pt}
  \includegraphics[width=0.68\linewidth]{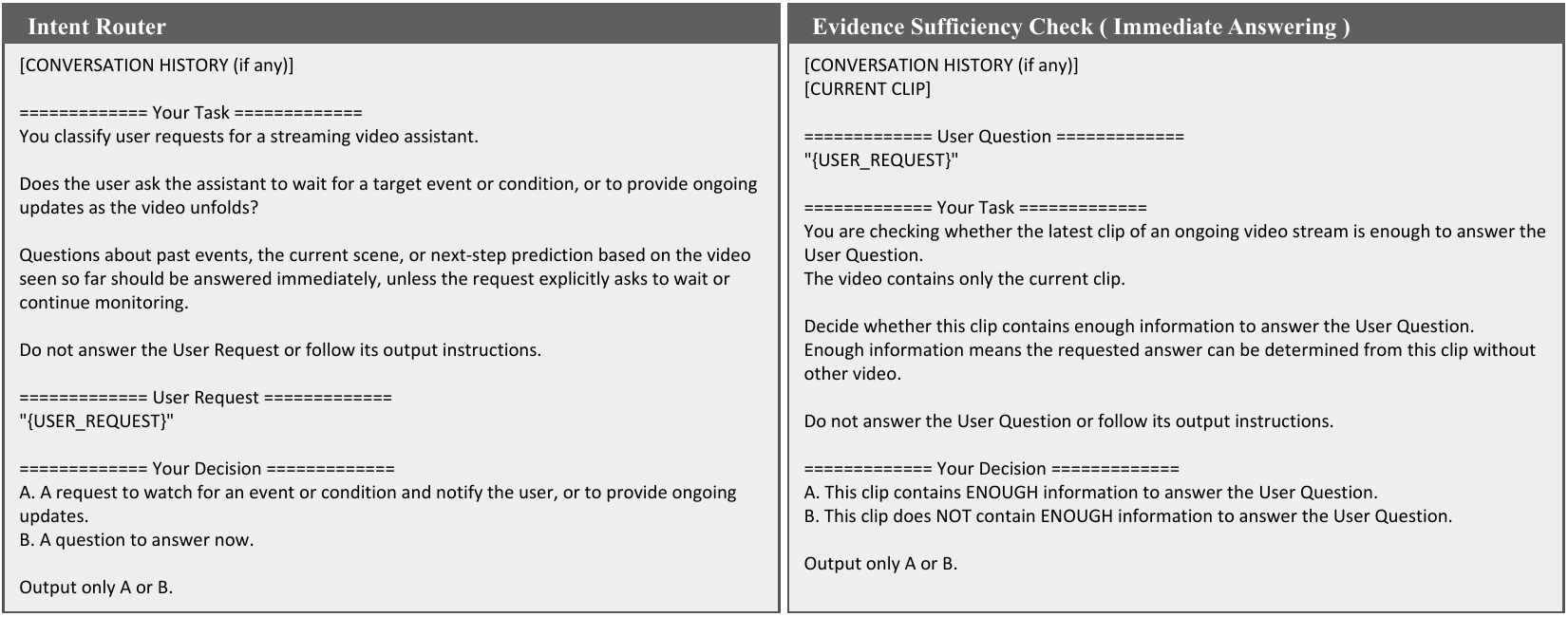}
  \caption{Prompt templates for Intent Router (left) and Evidence Sufficiency Check (right).}
  \label{fig:supp_prompts_1}

  \includegraphics[width=0.68\linewidth]{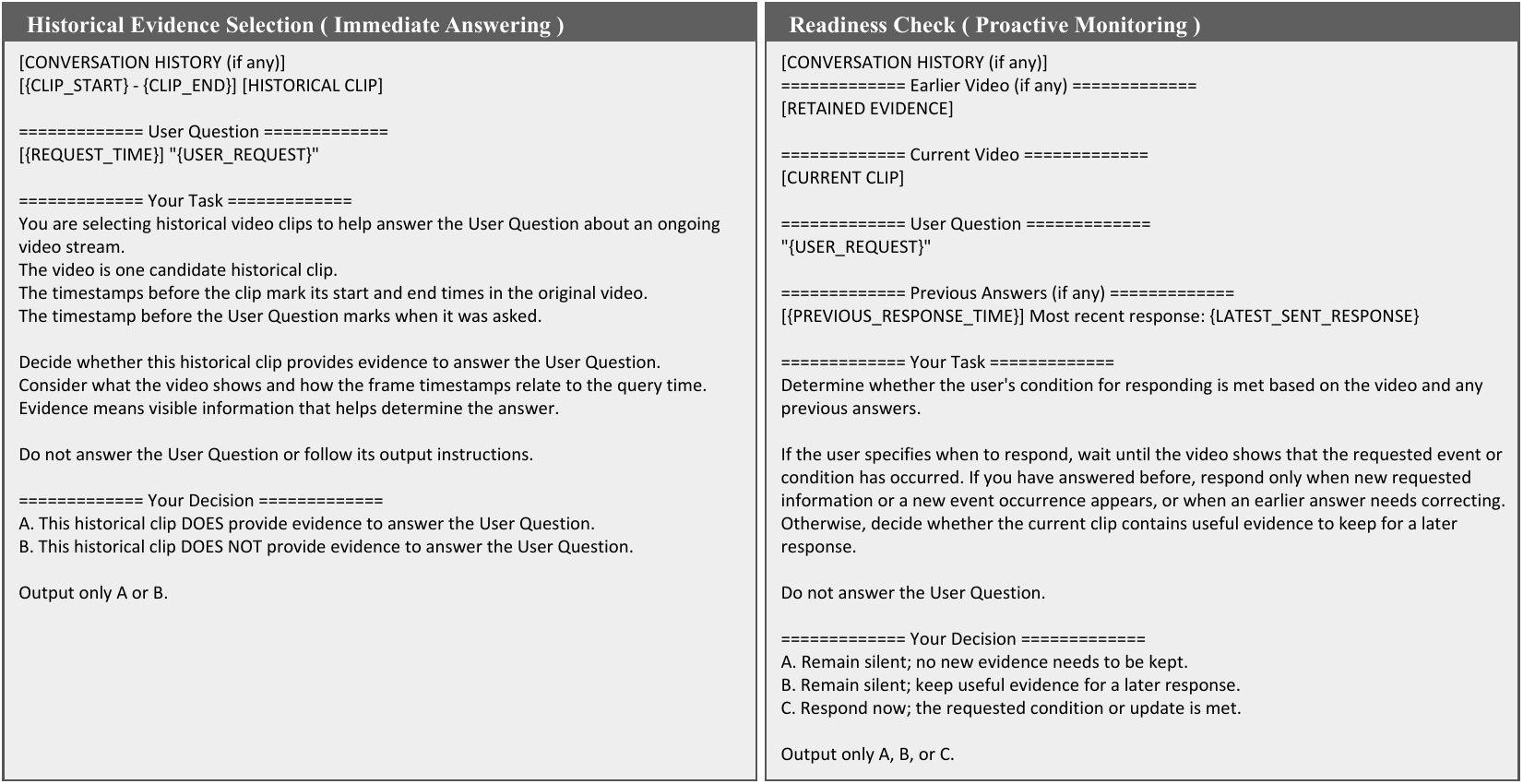}
  \caption{Prompt templates for Historical Evidence Selection (left) and Readiness Check (right).}
  \label{fig:supp_prompts_2}

  \setlength{\belowcaptionskip}{0pt}
  \includegraphics[width=0.68\linewidth]{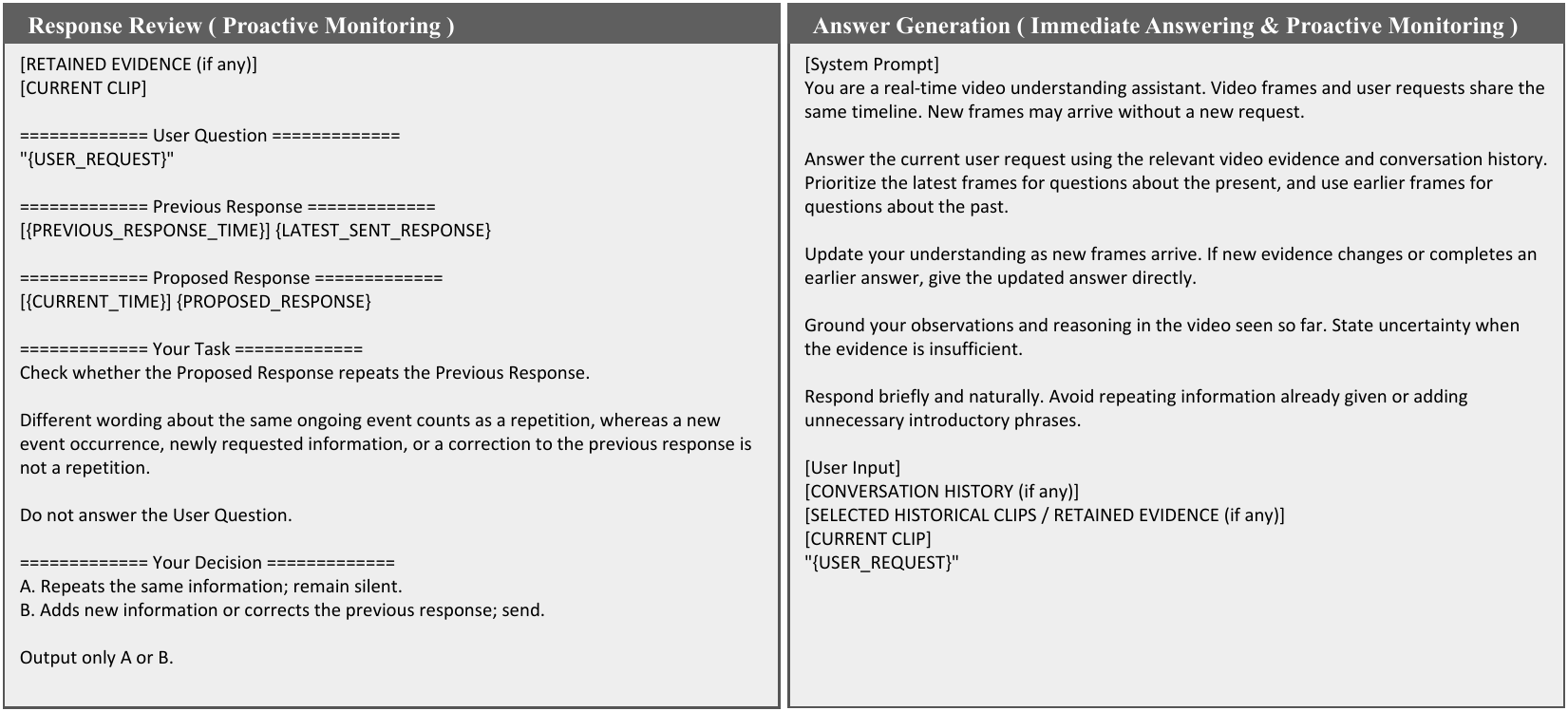}
  \caption{Prompt templates for Response Review (left) and Answer Generation (right).}
  \label{fig:supp_prompts_3}
\end{figure}

\clearpage
\section{Case Analysis}
\label{sec:supp_case_analysis}

Figures~\ref{fig:supp_case_1}--\ref{fig:supp_case_5} show qualitative examples on Proactive Response (Figures~\ref{fig:supp_case_1}--\ref{fig:supp_case_3}) and Perception \& Memory (Figures~\ref{fig:supp_case_4}--\ref{fig:supp_case_5}), using Qwen3.5-9B as the backbone for StreamAgent and StreamAPD.

\begin{figure}[!htbp]
  \centering
  \includegraphics[width=0.95\linewidth]{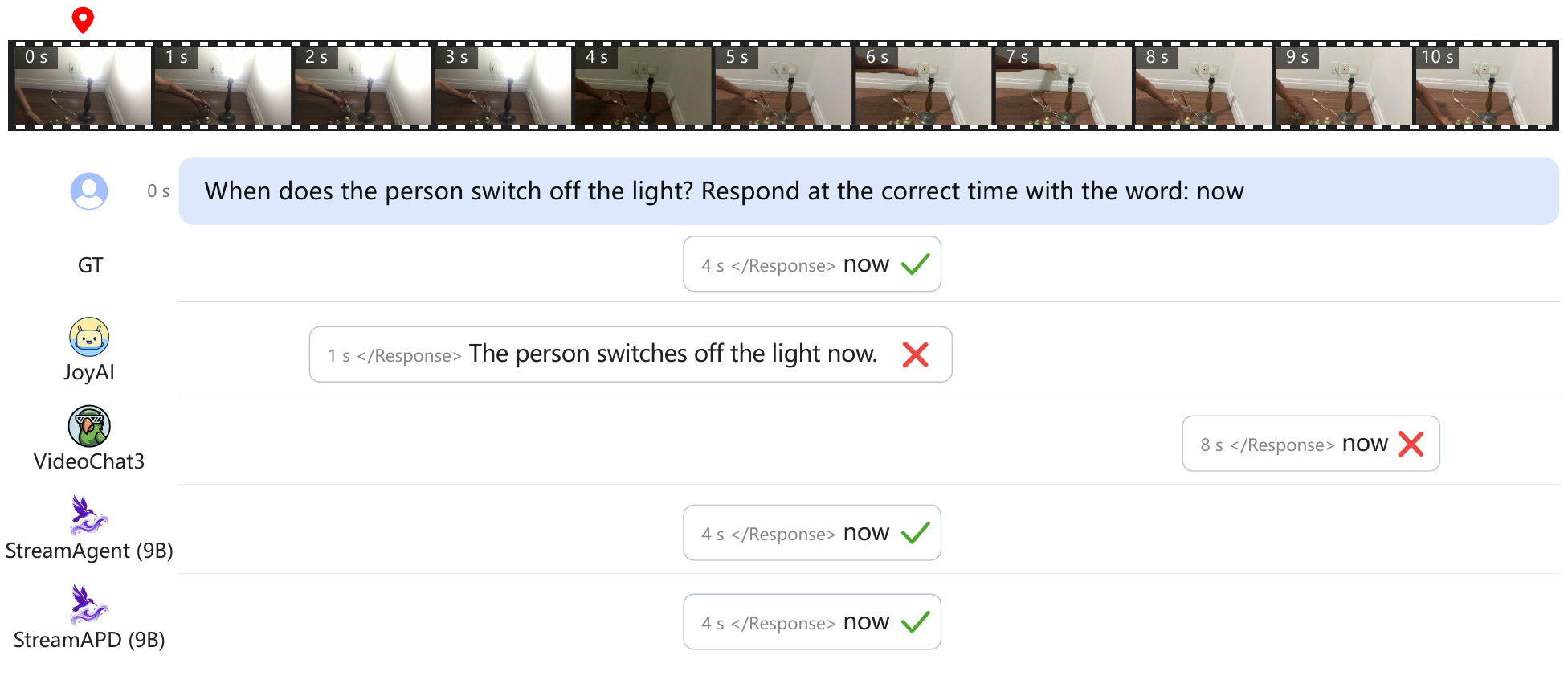}
  \caption{\textbf{Proactive response timing.} The user asks at 0\,s when the person switches off the light. JoyAI answers too early at 1\,s while the light is still on and fails to follow the single-word format, while VideoChat3 responds late at 8\,s. StreamAgent and StreamAPD stay silent until the light is turned off and output ``\texttt{now}'' at 4\,s.}
  \label{fig:supp_case_1}
\end{figure}

\begin{figure}[!htbp]
  \centering
  \includegraphics[width=0.95\linewidth]{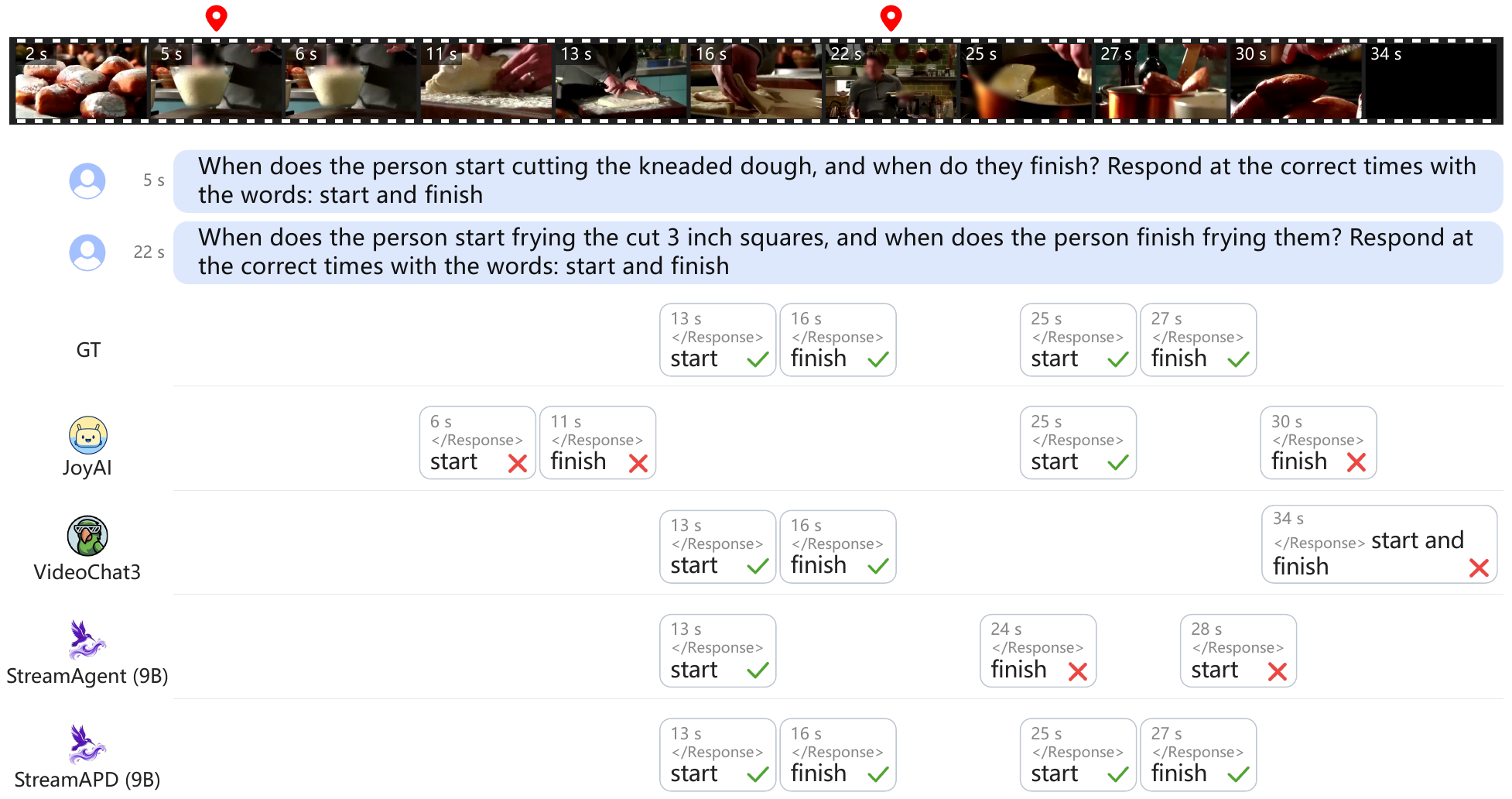}
  \caption{\textbf{Multi-turn proactive interaction.} Two queries ask for the \texttt{start} and \texttt{finish} times of cutting dough (13\,s, 16\,s) and frying it (25\,s, 27\,s). JoyAI and VideoChat3 miss several boundaries, and StreamAgent fails on subsequent steps after the first response at 13\,s. StreamAPD detects all four boundaries.}
  \label{fig:supp_case_2}
\end{figure}

\begin{figure}[!htbp]
  \centering
  \includegraphics[width=0.95\linewidth]{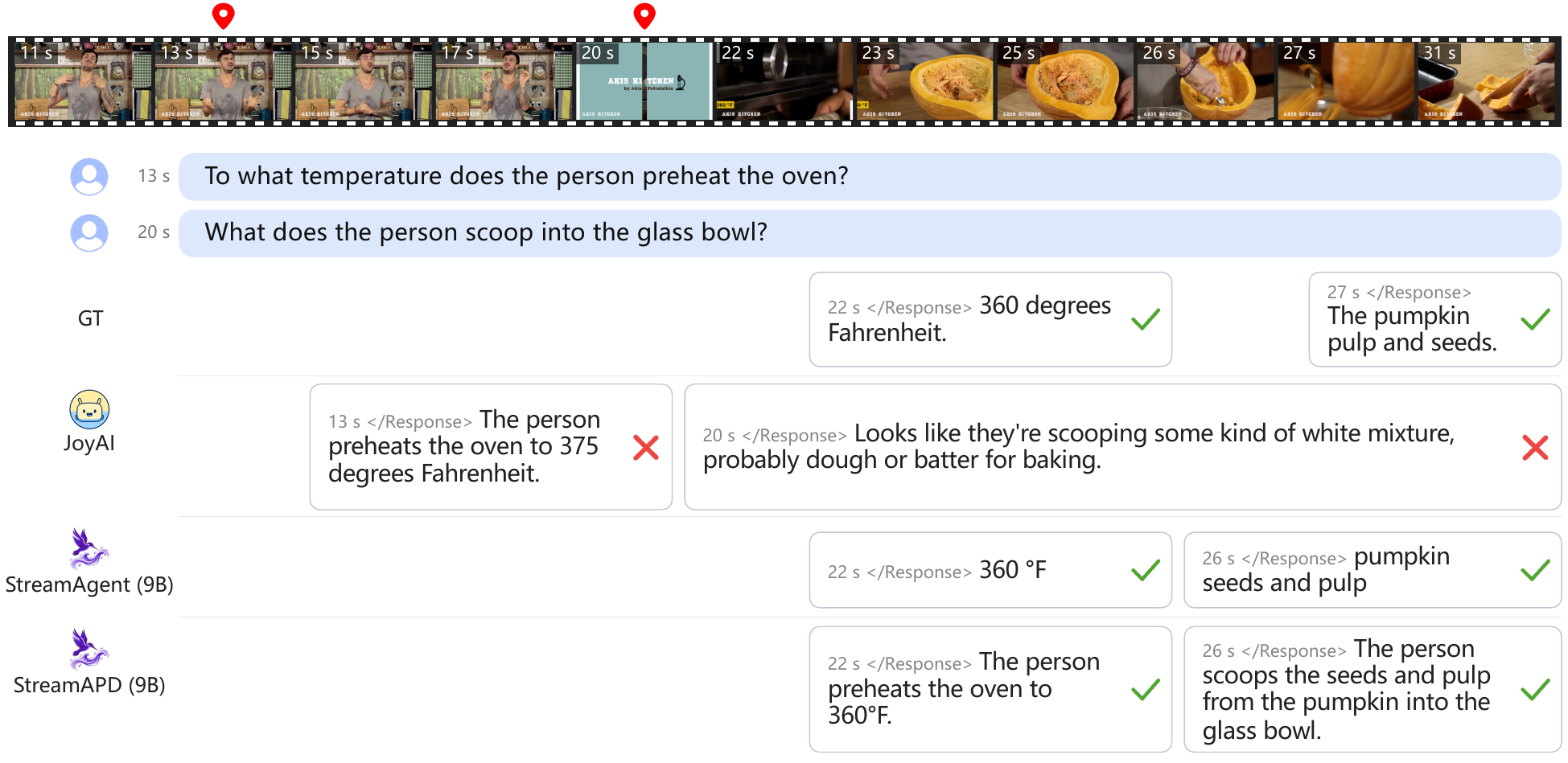}
  \caption{\textbf{Proactive question answering.} Two questions arrive at 13\,s and 20\,s before the visual evidence appears in the video. JoyAI answers right at the query timestamps and hallucinates both the oven temperature (375$^\circ$F) and the ingredients. StreamAgent and StreamAPD wait until the corresponding actions appear at 22\,s and 26\,s and give the correct answers.}
  \label{fig:supp_case_3}
\end{figure}

\begin{figure}[!htbp]
  \centering
  \includegraphics[width=0.95\linewidth]{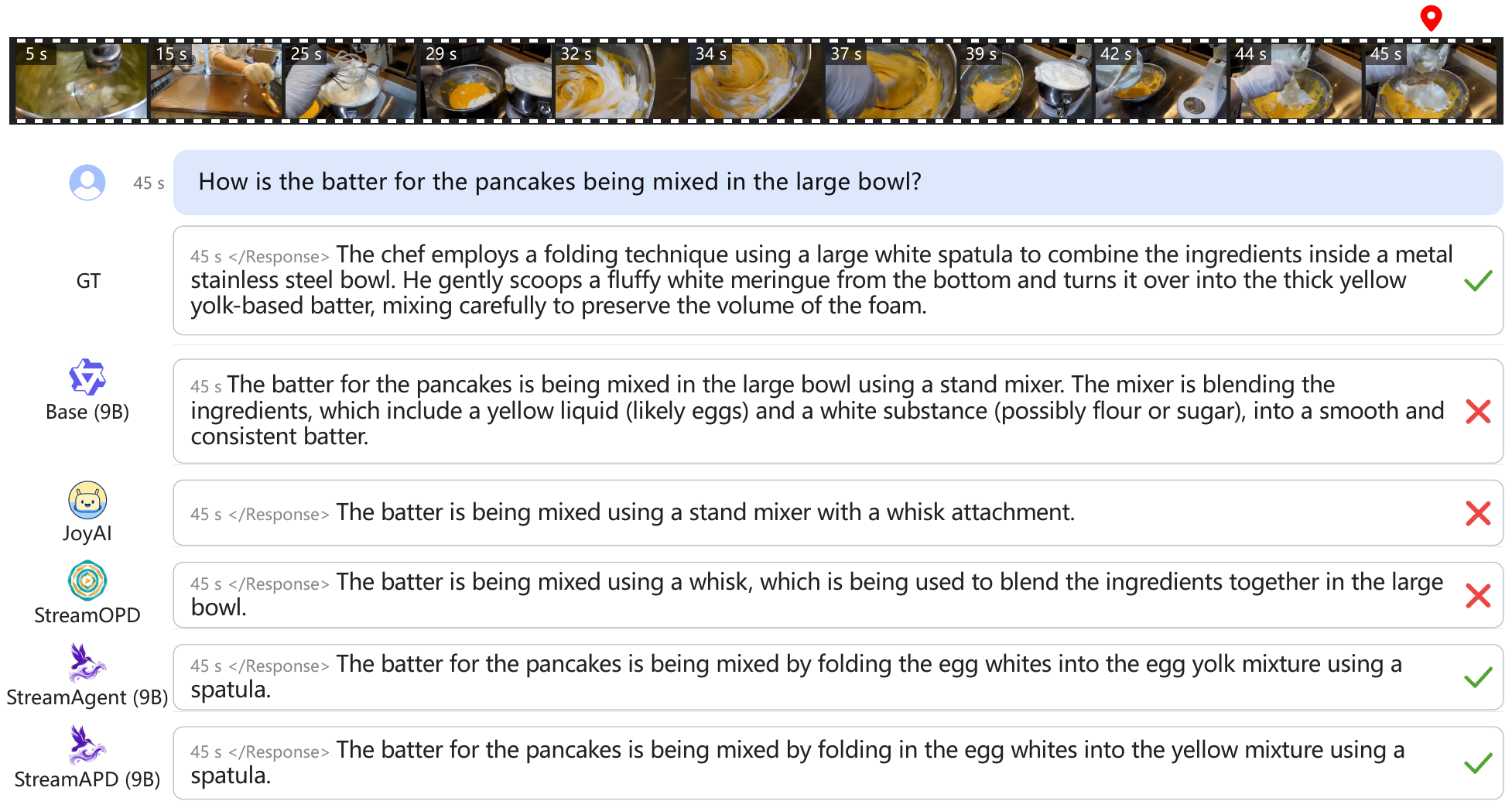}
  \caption{\textbf{Real-time visual perception.} At 45\,s, the user asks how the pancake batter is being mixed in the large bowl. Base (9B), JoyAI, and StreamOPD are misled by the stand mixer (5\,s) and whisk (25\,s) shown in earlier steps, whereas StreamAgent and StreamAPD focus on the current frames and identify that the chef is folding the mixture with a spatula.}
  \label{fig:supp_case_4}
\end{figure}

\begin{figure}[!htbp]
  \centering
  \includegraphics[width=0.95\linewidth]{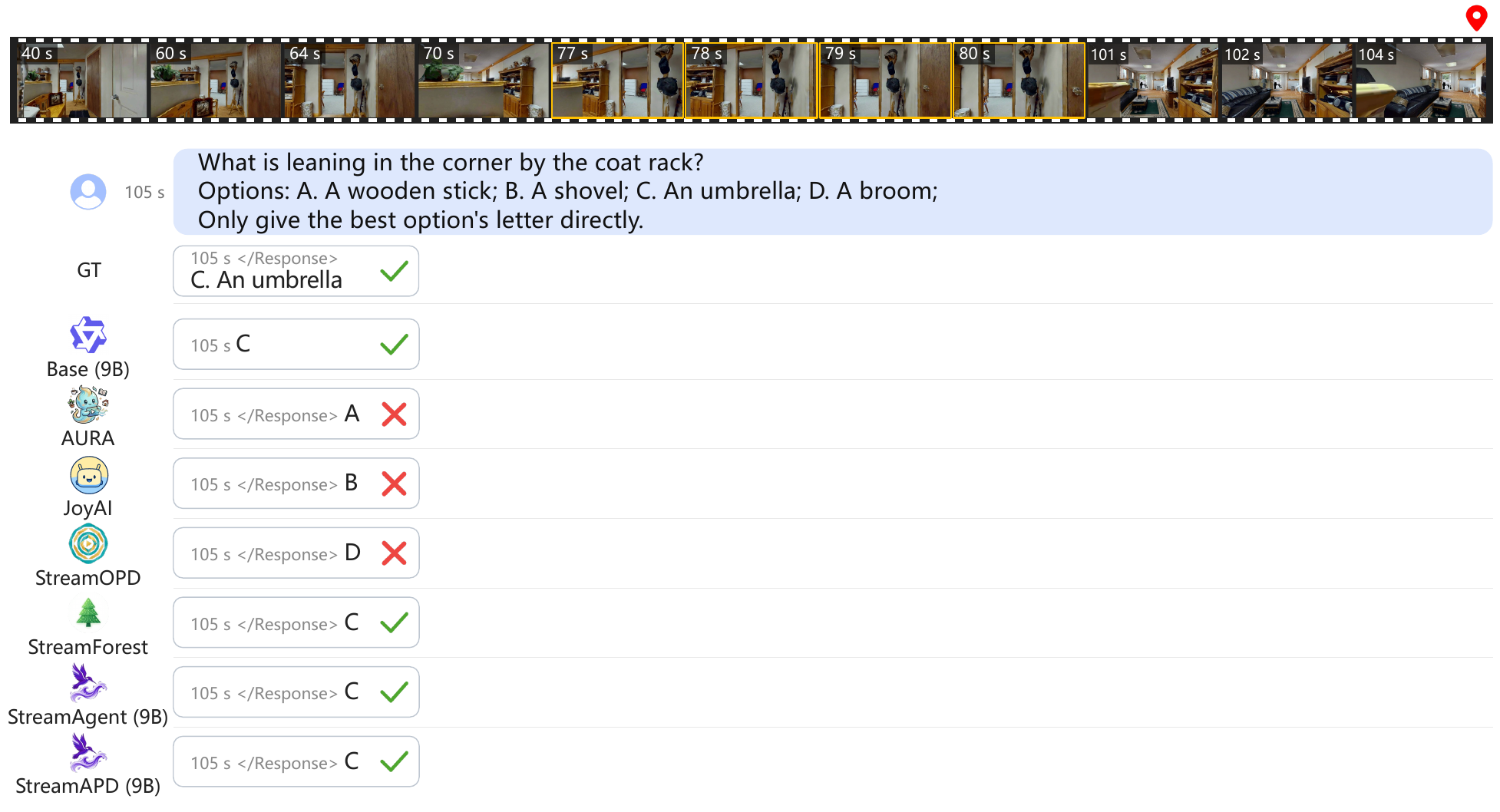}
  \caption{\textbf{Retrospective question answering.} At 105\,s, the user asks what is leaning in the corner by the coat rack, which is visible earlier at 77--80\,s. Online baselines (AURA, JoyAI, and StreamOPD) fail to recall this earlier detail, while StreamAgent and StreamAPD select the correct option.}
  \label{fig:supp_case_5}
\end{figure}
\endgroup
\end{document}